\documentclass[lettersize,journal]{IEEEtran}
\usepackage{amsmath,amsfonts,amssymb}
\usepackage{algorithmic}
\usepackage{algorithm}
\usepackage{array}
\usepackage[caption=false,font=normalsize,labelfont=sf,textfont=sf]{subfig}
\usepackage{textcomp}
\usepackage{stfloats}
\usepackage{url}
\usepackage{verbatim}
\usepackage{graphicx}
\usepackage{cite}
\usepackage{booktabs}
\usepackage{xcolor}
\newcommand{\E}{\mathbb{E}}
\newcommand{\R}{\mathbb{R}}
\newcommand{\one}{\mathbf{1}}
\newcommand{\cube}{\{-1,1\}}
\newcommand{\Inf}{\mathrm{Inf}}
\newcommand{\Stab}{\mathrm{Stab}}
\newcommand{\KLs}{\mathrm{KL}_{\mathrm{sym}}}
\newcommand{\CE}{\mathrm{CE}}
\newcommand{\Neff}{N_{\mathrm{eff}}}
\newtheorem{proposition}{Proposition}
\newtheorem{corollary}{Corollary}
\newtheorem{remark}{Remark}

\begin{document}

\title{Noise-Stable Attention: A Boolean Fourier-Analytic\\ View of Relation Selection in Vision Transformers}

\author{Mohamed~Anouar~Borgi, Taher~Khadhraoui, Ji~Shi, Thanh~Phuong~Nguyen, and Demetrio~Labate
\thanks{This work has been submitted to the IEEE for possible publication. Copyright may be transferred without notice, after which this version may no longer be accessible.}%
\thanks{M. A. Borgi is with the LRMAN Laboratory, ISSAT Kasserine, University of Kairouan, Tunisia (corresponding author; e-mail: anoir.borgi@gmail.com).}%
\thanks{T. Khadhraoui is with the Faculty of Science of Monastir, University of Monastir, Tunisia (e-mail: khadhra.th@gmail.com).}%
\thanks{J. Shi is with the Department of Mathematics, University of Houston, Houston, TX, USA (e-mail: shijibest@gmail.com).}%
\thanks{T. P. Nguyen is with I3S, CNRS, UMR 7271, Universit\'e C\^ote d'Azur, Sophia Antipolis, France (e-mail: thanh-phuong.nguyen@univ-cotedazur.fr).}%
\thanks{D. Labate is with the Department of Mathematics, University of Houston, Houston, TX, USA (e-mail: dlabate2@central.uh.edu).}}

\markboth{}{}

\maketitle

% ===========================================================================
\begin{abstract}
Removing query--key relations at random (DropKey) and asking two perturbed passes to agree (R-Drop) regularize Vision Transformers (ViTs) effectively, but why they work, and how the removal should be designed, is not understood. We view the output of a ViT as a Boolean function of the mask of its relations, so that DropKey removal is the noise operator $T_\rho$ applied at the full-attention anchor. This view gives two explanations. First, consistency against the anchor (NSA) is the sum of a variance and a bias term, whereas consistency between two noised passes is twice the variance alone; accordingly, the two-pass form is better when training from scratch ($+4.4$ points of top-4 accuracy on CIFAR-100), and the anchored form when fine-tuning a pretrained model, whose anchor is accurate. Second, a first-order analysis of the masked softmax shows that stability alone does not tell the model where to attend, whereas non-uniform removal probabilities do. We therefore propose NSA-H, in which coarse parent tokens set these probabilities for the relations of their children, and we prove which share of the cost the parents can steer. Against a compute-matched baseline, our objectives raise the top-4 accuracy by $10$ to $12$ points on CIFAR-100 and Tiny-ImageNet, and the guidance adds about one point where the parents can represent the structure of attention. On ImageNet-1K, fine-tuning DeiT-S with NSA-H keeps its full-attention accuracy and raises its top-4 accuracy from $45.9\%$ to $57.3\%$.
\end{abstract}


% ===========================================================================
\section{Introduction}
\IEEEPARstart{V}{ision} Transformers (ViTs)~\cite{dosovitskiy2021vit,touvron2021deit} have become a standard architecture for image recognition and dense prediction~\cite{zheng2021setr,strudel2021segmenter}. In multi-head self-attention~\cite{vaswani2017attention}, an image split into $N$ patches gives rise to $N^2$ query--key relations per head and per layer, all of which take part in the computation, whether or not they are useful for the task. Two simple training devices act on these relations: DropKey~\cite{li2023dropkey} removes relations at random before the softmax, and R-Drop~\cite{liang2021rdrop} asks two randomly perturbed forward passes to agree. Combined, they are effective, but it is not understood \emph{why}, what they do to the attention of the model, or how the random removal should be designed. Attention weights do not answer these questions, since large weights do not necessarily indicate large influence on the output~\cite{jain2019attention,wiegreffe2019attention,darcet2024registers}, and the proxies used to sparsify or prune attention~\cite{wang2022kvt,rao2021dynamicvit,bolya2023tome,michel2019sixteen,voita2019analyzing} do not measure how much the prediction changes when relations are removed.

We answer these questions with the analysis of Boolean functions~\cite{odonnell2014analysis}. We associate a binary variable with each relation and regard the output of the network as a function of the resulting mask. The standard ViT is the all-ones mask, the \emph{anchor}, and the noise operator $T_\rho$ applied at the anchor removes each relation independently with probability $(1-\rho)/2$, which is exactly the removal of DropKey. Consistency under this noise can be enforced against the anchor, which we call noise-stable attention (NSA), or between two noised passes, which is R-Drop applied to DropKey masks. This view gives two explanations.

\emph{First, what the consistency controls.} The anchored penalty is the sum of a variance term and a bias term that pulls the noised predictions toward the full-attention one, with Fourier coefficients of order $k$ weighted by $1-\rho^k$; the two-pass penalty is twice the variance alone. Which form is better therefore depends on the quality of the anchor: when training from scratch, the full-attention prediction is still being learned and the two-pass form is more accurate, by $4.4$ points of top-4 accuracy on CIFAR-100; when fine-tuning a pretrained DeiT-S on ImageNet-1K, the anchor is accurate from the start and the anchored form keeps sparse attention about $7$ points more accurate.

\emph{Second, what the consistency does not control.} To first order, the instability of a masked softmax is a dispersion-weighted participation term, which can be made small either by attending to a few tokens with coherent values or by spreading attention over many tokens. Stability alone therefore does not tell the model which relations to rely on, and an untargeted entropy penalty even rewards a degenerate solution in which each query attends to itself. What does steer attention is a \emph{non-uniform} removal probability: the stability term then penalizes attention placed on the relations that are removed often.

These explanations lead to a better mask. In NSA-H, patches are grouped into coarse \emph{parent} regions, the parents attend to one another, and their attention sets the removal probabilities of the relations between their children, at an unchanged average rate. The analysis also bounds what such guidance can do: to first order, parents can steer only the part of the cost of a relation that is constant over pairs of parents, which we measure at $36\%$ to $40\%$ of its variation. This explains why the gain of the guidance is real but modest, and a fine-relation index predicts on which datasets it appears.

Empirically, the clearest effect concerns sparse attention. Training a standard ViT twice as long improves its accuracy with full attention but, on the two harder datasets we consider, lowers its accuracy when each query keeps only its four strongest relations. Models trained with our objectives keep the information in their strongest relations: they remain accurate when attention is made sparse, when relations are removed, or when heads are pruned, and they vary less across seeds.

\noindent Our contributions are as follows.
\begin{itemize}
\item We formalize the output of a ViT as a function on the Boolean cube of relation masks, derive an exact bias--variance decomposition of the anchored consistency penalty, and show that the two-pass penalty of R-Drop applied to relation masks is twice its variance term; this explains why the two-pass form is better when training from scratch and the anchored form when fine-tuning (Section~\ref{sec:method}).
\item We give a first-order characterization of the stability of a masked softmax under uniform and non-uniform removal, which matches measured instabilities within $5\%$; it shows that stability is compatible with diffuse attention, explains the collapse of an untargeted entropy penalty, and shows how non-uniform removal steers attention.
\item We propose NSA-H, in which parent tokens redistribute the removal probabilities of their children's relations, prove which part of the cost the parents can steer, and introduce a fine-relation index that predicts when the guidance helps.
\item On CIFAR-10, CIFAR-100~\cite{krizhevsky2009learning}, and Tiny-ImageNet~\cite{le2015tiny}, against standard and compute-matched training, register tokens~\cite{darcet2024registers}, DropKey, and R-Drop with DropKey masks, our objectives improve the top-4 accuracy by up to $12$ points over the compute-matched baseline, at a cost in full-attention accuracy on the two easier datasets that we report, and the two-pass objective transfers to CvT and CaiT. On ImageNet-1K~\cite{deng2009imagenet}, fine-tuning DeiT-S with NSA-H keeps its full-attention accuracy and improves its top-4 accuracy by $11.5$ points; on pretrained backbones fine-tuned on Pascal VOC, our objectives also improve the localization of gradient-based explanation maps.
\end{itemize}

% ===========================================================================
\section{Related Work}\label{sec:related}
\emph{Analysis of Boolean functions.} Fourier analysis on the Boolean cube~\cite{odonnell2014analysis}, with hypercontractivity~\cite{bonami1970etude,beckner1975inequalities,nelson1973free,gross1975logarithmic}, yields the KKL theorem~\cite{kahn1988influence}, Friedgut's junta theorem~\cite{friedgut1998boolean}, the theory of noise sensitivity~\cite{benjamini1999noise}, and ``Majority is Stablest''~\cite{mossel2010noise}. In learning theory, low-degree spectral concentration implies learnability~\cite{linial1993constant,klivans2004learning}; in deep learning, it relates to the spectral bias of neural networks~\cite{rahaman2019spectral}, and dropout has been shown to regularize high-order interactions~\cite{lengerich2022dropout}. Gaussian noise underlies randomized smoothing~\cite{cohen2019certified}, diffusion models~\cite{ho2020denoising,song2021score}, and Tikhonov regularization~\cite{bishop1995training}. In these works the variables are inputs or hidden units; ours are the relations of the attention mechanism.

\emph{Stochastic regularization of attention.} Dropout~\cite{srivastava2014dropout} and stochastic depth~\cite{huang2016deep} are standard in ViT training~\cite{touvron2021deit}. DropAttention~\cite{lin2019dropattention} applies dropout to attention weights after the softmax, and DropKey~\cite{li2023dropkey} masks keys before the softmax, so that the remaining weights are renormalized; our relation mask is the same operation viewed as a draw from $N_\rho(\one)$. Pseudo-ensembles~\cite{bachman2014learning} and R-Drop~\cite{liang2021rdrop} enforce consistency between perturbed passes; applied to relation masks, R-Drop gives the two-pass form of our objective, which we call R-Drop + DropKey. Our analysis relates the two forms (Proposition~\ref{prop:twopass}), explains what such consistency does and does not promote, and designs the noise accordingly.

\emph{Sparse attention, pruning, and multi-scale attention.} Sparse attention uses fixed~\cite{child2019generating,zaheer2020bigbird} or top-$k$~\cite{wang2022kvt} patterns; token pruning and merging remove or combine uninformative tokens~\cite{rao2021dynamicvit,liang2022evit,bolya2023tome,zhang2026tofe}, and other designs factorize global attention into local windows~\cite{qin2025favit}. Many heads can be removed at test time, ranked by gradient importance~\cite{michel2019sixteen} or confidence~\cite{voita2019analyzing}, and attention entropy indicates training stability~\cite{zhai2023stabilizing}. Hierarchical ViTs compute attention at several scales~\cite{liu2021swin,wang2021pvt,yang2021focal,chen2021crossvit}, and the aggregation graph of a ViT has been related to its accuracy~\cite{chen2025relational}; these designs change the computation at inference, whereas NSA-H uses coarse tokens only during training, to shape the noise. Guided dropout for weakly supervised localization hides the most discriminative regions~\cite{choe2019attention}; NSA-H follows the opposite logic and removes more often the relations that the coarse level deems irrelevant.

\emph{Visual explanations.} Attention rollout~\cite{abnar2020quantifying} and relevance propagation~\cite{chefer2021transformer} aggregate attention across layers; self-supervised ViTs produce maps that segment objects~\cite{caron2021emerging}. Grad-CAM~\cite{selvaraju2017gradcam}, Score-CAM~\cite{wang2020scorecam}, and RISE~\cite{petsiuk2018rise} weight activations by gradients, by score changes, or by random input masks; we evaluate the maps of models trained with our objectives against object masks (Section~\ref{sec:exp-pretrained}).

% ===========================================================================
\section{Background: Analysis of Boolean Functions}\label{sec:background}

We follow the notation of~\cite{odonnell2014analysis}. Let $n\ge1$ and $f:\cube^n\to\R$. Unless stated otherwise, $x$ is uniformly distributed on $\cube^n$.

\subsection{Fourier--Walsh Expansion}
For $S\subseteq[n]$, the parity function $\chi_S(x)=\prod_{i\in S}x_i$ (with $\chi_\emptyset\equiv1$) forms an orthonormal basis of $L^2(\cube^n)$. Every $f$ has a unique expansion
\begin{equation}\label{eq:fourier}
f(x)=\sum_{S\subseteq[n]}\hat f(S)\,\chi_S(x),\qquad \hat f(S)=\E_x\big[f(x)\chi_S(x)\big],
\end{equation}
and Parseval's identity gives $\E_x[f(x)^2]=\sum_S\hat f(S)^2$. The coefficient $\hat f(S)$ measures the pure interaction of the variables in $S$; we call $|S|$ its \emph{order} or \emph{degree}.

\subsection{Noise Operator and Noise Stability}
For $\rho\in[-1,1]$ and $x\in\cube^n$, we write $y\sim N_\rho(x)$ when the coordinates of $y$ are drawn independently with $y_i=x_i$ with probability $\frac{1+\rho}{2}$ and $y_i=-x_i$ otherwise, so that $\E[x_iy_i]=\rho$. The noise operator is
\begin{equation}\label{eq:noiseop}
T_\rho f(x)=\E_{y\sim N_\rho(x)}\big[f(y)\big]=\sum_{S\subseteq[n]}\rho^{|S|}\,\hat f(S)\,\chi_S(x).
\end{equation}
The second equality follows from $\E_{y\sim N_\rho(x)}[\chi_S(y)]=\prod_{i\in S}\E[y_i]=\rho^{|S|}\chi_S(x)$ and holds for \emph{every} $x$. The operator therefore damps the coefficient of order $k$ by $\rho^k$. The noise stability of $f$ is
\begin{equation}\label{eq:stab}
\Stab_\rho[f]=\E_{x,\;y\sim N_\rho(x)}\big[f(x)f(y)\big]=\sum_{S}\rho^{|S|}\hat f(S)^2 .
\end{equation}

Influences, the structural results that guide our design (hypercontractivity, Friedgut's junta theorem, and ``Majority is Stablest''), and the Gaussian counterpart of $T_\rho$ are recalled in Section~\ref{sec:supp-bg} in the appendix.

% ===========================================================================
% ===========================================================================
\section{Method}\label{sec:method}

\begin{figure*}[!t]
\centering
\includegraphics[width=\textwidth]{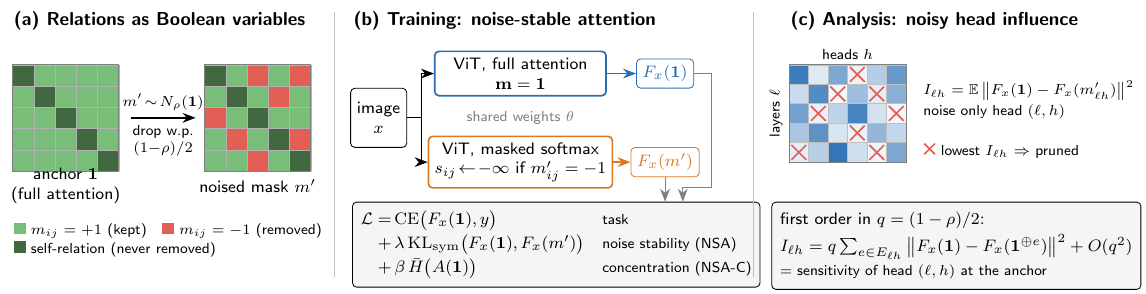}
\caption{Overview. (a) Each query--key relation of each head and layer is a Boolean variable; the standard ViT is the all-ones anchor $\one$, and the noise operator draws $m'\sim N_\rho(\one)$ by removing each relation with probability $(1-\rho)/2$ (self-relations are always kept). (b) Training: the clean pass and a relation-perturbed pass share the same weights; the loss combines the task loss, a noise-stability term, and, for NSA-C, an attention-entropy term. (c) Analysis: the noisy influence of a head is the expected change of the prediction when only the relations of that head are perturbed; to first order it is the sensitivity of the head at the anchor, and it is used to rank heads for pruning (the appendix). In NSA-H (Section~\ref{sec:nsah}), the uniform distribution $N_\rho(\one)$ in (a)--(b) is replaced by guided removal probabilities computed from parent tokens.}
\label{fig:method}
\end{figure*}

\subsection{Attention as a Function of a Relation Mask}
Fig.~\ref{fig:method} gives an overview of the method. Consider a ViT with $L$ layers and $H$ heads per layer, operating on $T=N+1$ tokens (one class token and $N$ patch tokens). In head $h$ of layer $\ell$, query $i$ attends to key $j$ through the score $s^{\ell h}_{ij}=\langle q_i,k_j\rangle/\sqrt{d_h}$. We introduce a mask variable $m^{\ell h}_{ij}\in\cube$ for every relation with $i\neq j$, where $+1$ means that the relation is kept, and collect them in $m\in\cube^n$ with $n=LHT(T-1)$. The masked attention weights are
\begin{equation}\label{eq:masked}
A^{\ell h}_{ij}(m)=\frac{\exp\big(s^{\ell h}_{ij}\big)\,\mathbb{I}\big[m^{\ell h}_{ij}=1\big]}{\sum_{k}\exp\big(s^{\ell h}_{ik}\big)\,\mathbb{I}\big[m^{\ell h}_{ik}=1\big]},
\end{equation}
where self-relations ($k=i$) are always included, so that the denominator never vanishes. For an input $x$, we define
\begin{equation}
F_x:\cube^n\to\Delta^{C-1},\qquad F_x(m)=\mathrm{softmax}\big(f_\theta(x;m)\big),
\end{equation}
the class-probability vector produced when attention is computed with mask $m$. The standard ViT is $F_x(\one)$: the all-ones mask is the \emph{anchor}. Removing relations before the softmax, as in~\eqref{eq:masked}, renormalizes the remaining weights, which is the operation used in DropKey~\cite{li2023dropkey}.

The Fourier expansion~\eqref{eq:fourier} of $F_x$ (applied coordinatewise) decomposes the prediction into contributions of sets of relations: $\hat F_x(S)$ is the pure interaction effect of the relations in $S$. A model whose prediction depends on relations mostly through low-order terms relies on relations individually or in small groups; high-order terms correspond to effects that only appear when many specific relations are simultaneously present.

\subsection{Noise Operator at the Anchor}
Let $m'\sim N_\rho(\one)$ with $\rho\in[0,1]$: each relation is kept with probability $p=\frac{1+\rho}{2}$ and removed with probability $q=\frac{1-\rho}{2}$, independently. Since~\eqref{eq:noiseop} holds pointwise,
\begin{equation}\label{eq:anchor}
\E_{m'\sim N_\rho(\one)}\big[F_x(m')\big]=T_\rho F_x(\one)=\sum_{S}\rho^{|S|}\hat F_x(S),
\end{equation}
because $\chi_S(\one)=1$ for all $S$. The averaged prediction under random relation removal is thus the anchor prediction $F_x(\one)=\sum_S\hat F_x(S)$ with its order-$k$ components damped by $\rho^k$.

\begin{proposition}[Anchored bias--variance decomposition]\label{prop:biasvar}
For every $x$ and $\rho\in[0,1]$,
\begin{multline}\label{eq:biasvar}
\E_{m'\sim N_\rho(\one)}\big\|F_x(\one)-F_x(m')\big\|^2
=\sum_{c=1}^{C}\mathrm{Var}_{m'}\big[F_{x,c}(m')\big]\\
+\Big\|\sum_{S\neq\emptyset}\big(1-\rho^{|S|}\big)\hat F_x(S)\Big\|^2 .
\end{multline}
\end{proposition}
\begin{IEEEproof}
For a random vector $Z$ and a constant $a$, $\E\|a-Z\|^2=\sum_c\mathrm{Var}[Z_c]+\|a-\E Z\|^2$. Take $a=F_x(\one)=\sum_S\hat F_x(S)$ and $Z=F_x(m')$, and use~\eqref{eq:anchor}; the term $S=\emptyset$ cancels.
\end{IEEEproof}

The bias term weights the coefficient of order $k$ by $1-\rho^k$, which increases with $k$: penalizing~\eqref{eq:biasvar} discourages a prediction at the anchor that differs from its noise-averaged version through high-order relation interactions. Note that, unlike the uniform-measure stability~\eqref{eq:stab}, the bias term is a norm of a signed sum of coefficients rather than a sum of squares; we use it as an interpretation of what the penalty controls, not as a spectral identity. In practice we measure the discrepancy with the symmetric Kullback--Leibler divergence $\KLs(P,Q)=\frac12\big[\mathrm{KL}(P\|Q)+\mathrm{KL}(Q\|P)\big]$, which to second order is the $\chi^2$-weighted version of the squared distance in~\eqref{eq:biasvar}: for $Q$ close to $P$, $\KLs(P,Q)=\frac12\sum_c(P_c-Q_c)^2/P_c+O(\|P-Q\|^3)$.

The anchor is not the only possible reference. Penalizing the disagreement between two noised passes, as in pseudo-ensembles~\cite{bachman2014learning} and R-Drop~\cite{liang2021rdrop}, removes the bias term.

\begin{proposition}[Two-pass consistency]\label{prop:twopass}
Let $m'$ and $m''$ be drawn independently from $N_\rho(\one)$. For every $x$ and $\rho\in[0,1]$,
\begin{equation}\label{eq:twopass}
\E_{m',m''}\big\|F_x(m')-F_x(m'')\big\|^2=2\sum_{c=1}^{C}\mathrm{Var}_{m'}\big[F_{x,c}(m')\big],
\end{equation}
and every relation $e$ satisfies $\E[m'_em''_e]=\rho^2$.
\end{proposition}
\begin{IEEEproof}
For two independent copies $Z,Z'$ of a random vector, $\E\|Z-Z'\|^2=2\sum_c\mathrm{Var}[Z_c]$; take $Z=F_x(m')$ and $Z'=F_x(m'')$. The second claim follows from independence: $\E[m'_em''_e]=\E[m'_e]\,\E[m''_e]=\rho\cdot\rho$.
\end{IEEEproof}

The two-pass penalty is therefore twice the variance term of~\eqref{eq:biasvar}, without its bias term. Each relation has the same state in the two masks with probability $(1+\rho^2)/2$, as in a pair of $\rho^2$-correlated inputs, so the two-pass penalty is also a noise-stability objective, centered on the noise distribution rather than on the anchor. The difference matters for what the penalty asks of the model. The bias term asks the noised predictions to agree with the full-attention prediction, which may rely on information spread over many relations; the two-pass penalty only asks them to agree with each other and leaves the full-attention prediction to the task loss. Sections~\ref{sec:exp-twopass} and~\ref{sec:exp-imagenet} show that this difference is large when attention is made sparse, and that its sign depends on whether the full-attention prediction is accurate from the start of training.

\subsection{Stability Does Not Imply Concentration}
To understand what a model can do to reduce~\eqref{eq:biasvar}, we analyze a single row of a masked softmax. Fix a query with attention weights $a=(a_0,a_1,\ldots,a_{T-1})$ computed from~\eqref{eq:masked} with $m=\one$, where index $0$ denotes the self-relation, and values $v_j\in\R^{d}$. Under a mask that keeps the self-relation and keeps each other relation independently with probability $p=1-q$, the output is
\begin{equation}
o(m)=\frac{\sum_j\tilde m_j\,a_j\,v_j}{\sum_j\tilde m_j\,a_j},\qquad \tilde m_0=1,\ \ \tilde m_j\sim\mathrm{Bernoulli}(p),
\end{equation}
and $\bar o=o(\one)=\sum_ja_jv_j$.

\begin{proposition}[First-order instability of a masked softmax]\label{prop:softmax}
Assume $a_0>0$. As $q\to0$,
\begin{equation}\label{eq:softmax}
\E\big\|o(m)-\bar o\big\|^2=q\sum_{j\ge1}\Big(\frac{a_j}{1-a_j}\Big)^2\big\|v_j-\bar o\big\|^2+O(q^2).
\end{equation}
\end{proposition}
\begin{IEEEproof}
With probability $(1-q)^{T-1}$ no relation is removed and $o=\bar o$. With probability $q(1-q)^{T-2}=q+O(q^2)$ exactly relation $j\ge1$ is removed; then $o=(\bar o-a_jv_j)/(1-a_j)$, which is well defined because $a_j\le1-a_0<1$, and $o-\bar o=a_j(\bar o-v_j)/(1-a_j)$. Removing two or more relations has probability $O(q^2)$, and $\|o-\bar o\|\le2\max_j\|v_j\|$ since $o$ is a convex combination of the values. Summing the contributions gives~\eqref{eq:softmax}.
\end{IEEEproof}

\begin{corollary}\label{cor:neff}
Let $a_{\max}=\max_{j\ge1}a_j$ and $D(a,v)=\sum_{j\ge1}a_j^2\|v_j-\bar o\|^2$. The leading term of~\eqref{eq:softmax} lies between $q\,D(a,v)$ and $q\,D(a,v)/(1-a_{\max})^2$. If all values are at the same distance $\sigma$ from $\bar o$, then $D(a,v)=\sigma^2\sum_{j\ge1}a_j^2$, which is $\sigma^2/\Neff$ with $\Neff=\big(\sum_{j\ge1}a_j^2\big)^{-1}$ the effective number of attended tokens.
\end{corollary}

Corollary~\ref{cor:neff} identifies two ways of being stable to relation removal: \emph{spreading} attention over many tokens (large $\Neff$), or \emph{attending to tokens with coherent values} (small $\|v_j-\bar o\|$). The stability penalty is indifferent to which of the two the model uses. Spreading is consistent with the ``Majority is Stablest'' picture, in which high stability is obtained by functions that depend weakly on many variables~\cite{mossel2010noise}; coherence corresponds to attending to a small, internally consistent region, closer to the junta structure promoted by small total influence~\cite{friedgut1998boolean}.

Two ways of favoring concentration follow. The first is an entropy penalty: since the Shannon entropy upper-bounds the collision entropy, $H(a)\ge-\log\sum_ja_j^2$, a small entropy implies a small effective number of attended tokens. The second is to make the noise itself non-uniform, which is the purpose of NSA-H (Section~\ref{sec:nsah}).

\begin{remark}[Degenerate concentration]\label{rem:degenerate}
Equation~\eqref{eq:softmax} vanishes when $a_0\to1$: a query that attends only to itself is perfectly stable, because the self-relation is never removed, and its attention row has zero entropy. An entropy penalty computed over full rows therefore \emph{rewards} this degenerate solution, which removes information exchange between tokens instead of selecting informative relations. The task loss counteracts it only partially, and we observe it in practice (Section~\ref{sec:exp-prelim} in the appendix). Computing the entropy over the non-self relations, renormalized, removes the reward for self-attention but still does not indicate which relations should be kept.
\end{remark}

\subsection{Training Objective}
Let $\bar H_{\mathrm{ns}}(A)$ denote the Shannon entropy of the attention rows restricted to non-self relations and renormalized, averaged over heads, queries, and the layers $\ell\ge L/2$, computed at the anchor. We minimize
\begin{multline}\label{eq:loss}
\mathcal L(\theta)=\E_{(x,y)}\Big[\CE\big(F_x(\one),y\big)\\
+\lambda\,\E_{m'\sim\mathcal D}\KLs\big(F_x(\one),F_x(m')\big)
+\beta_t\,\bar H_{\mathrm{ns}}\big(A(\one)\big)\Big],
\end{multline}
with one Monte Carlo sample $m'$ per example and per step, where $\mathcal D$ is the mask distribution. With $\mathcal D=N_\rho(\one)$ and $\beta_t=0$ we obtain \emph{noise-stable attention} (NSA); with $\beta_t>0$, NSA with concentration (NSA-C), where $\beta_t$ increases linearly from $0$ to $\beta$ over the first part of training; with $\mathcal D$ the guided distribution of Section~\ref{sec:nsah} and $\beta_t=0$, NSA-H. The masks are sampled independently for each example, layer, head, and relation, and are applied before the softmax as in~\eqref{eq:masked}; self-relations are never removed. Training with $\CE(F_x(m'),y)$ alone, without the consistency term, corresponds to DropKey-style regularization~\cite{li2023dropkey}, which we use as an ablation. At test time the model is evaluated at the anchor, so inference is unchanged. The objective requires two forward passes per step; Section~\ref{sec:exp} therefore includes a baseline trained for twice as many epochs. The procedure is summarized in Algorithm~\ref{alg:nsa}.

\emph{Two-pass form.} Replacing the anchor by a second noised pass (Proposition~\ref{prop:twopass}) gives
\begin{multline}\label{eq:loss2p}
\mathcal L_{\mathrm{2P}}(\theta)=\E_{(x,y)}\,\E_{m',m''\sim\mathcal D}\Big[\tfrac12\CE\big(F_x(m'),y\big)\\
+\tfrac12\CE\big(F_x(m''),y\big)+\lambda\,\KLs\big(F_x(m'),F_x(m'')\big)\Big],
\end{multline}
with $m'$ and $m''$ drawn independently. With $\mathcal D=N_\rho(\one)$, this is R-Drop~\cite{liang2021rdrop} applied to DropKey masks, which we denote \emph{R-Drop + DropKey}; with the guided distribution of Section~\ref{sec:nsah}, \emph{R-Drop + NSA-H}. In Algorithm~\ref{alg:nsa}, the clean pass of line~2 is then replaced by a second noised pass drawn like the first, and the task loss is averaged over the two passes. The cost is the same as that of NSA, and the model is still evaluated at the anchor.

\subsection{Hierarchical Guidance of the Noise (NSA-H)}\label{sec:nsah}
\begin{figure*}[!t]
\centering
\includegraphics[width=\textwidth]{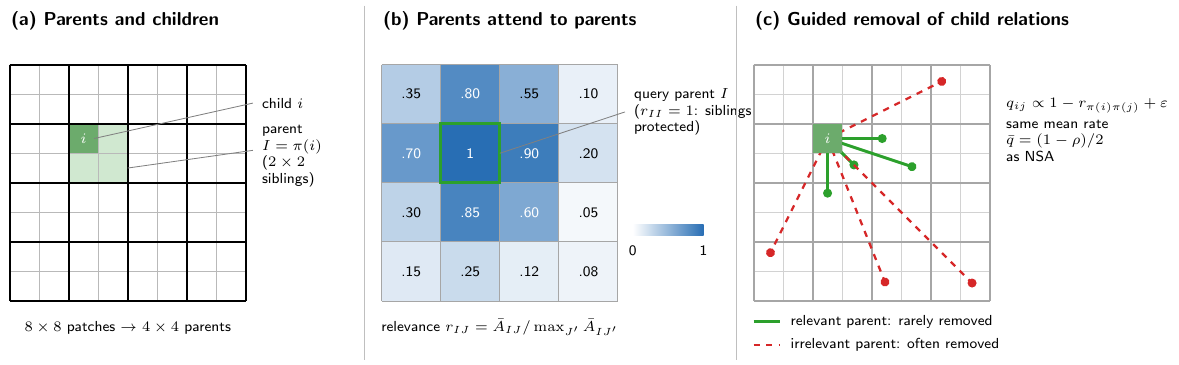}
\caption{Hierarchical guidance of the noise (NSA-H), schematic with illustrative values. (a) The $8\times8$ patch grid is partitioned into $2\times2$ blocks; each block is a parent whose token is the average of its four children. (b) In every layer and head, the parents attend to one another; the relevance $r_{IJ}$ of parent $J$ for parent $I$ is the parent attention normalized by its row maximum, and $r_{II}=1$. (c) For a child $i$, relations toward children of relevant parents and toward siblings are rarely removed (solid), whereas relations toward children of irrelevant parents are often removed (dashed). The removal probabilities are rescaled so that every row keeps the average rate $\bar q=(1-\rho)/2$ of NSA.}
\label{fig:nsah}
\end{figure*}

The intuition is that of a coarse view advising a fine one (Fig.~\ref{fig:nsah}). The image is divided into coarse regions, the \emph{parents}, each containing a few patches, its \emph{children}. Before the children's relations are perturbed, the parents attend to one another, which gives a coarse estimate of which regions matter to which. A relation between two children is then removed more often when their parents judged their own relation of little use, and less often when they judged it useful; relations between siblings, which belong to the same region, are protected. Because the stability objective penalizes attention placed on frequently removed relations (Proposition~\ref{prop:hetero} below), the children learn to concentrate their attention on the relations endorsed by their parents. The total amount of noise is the same as in NSA; only its allocation changes.

Formally, the patch grid is partitioned into non-overlapping $b\times b$ blocks, the \emph{parents}; let $\pi(i)$ denote the parent of patch token $i$ and $\mathcal C(I)=\pi^{-1}(I)$ the children of parent $I$. In every layer and head, the parent queries and keys are the averages of their children's, $\bar q_I=|\mathcal C(I)|^{-1}\sum_{i\in\mathcal C(I)}q_i$ and $\bar k_I$ likewise, which by linearity of the projections equals projecting the averaged tokens. The parents attend to one another,
\begin{equation}\label{eq:parentatt}
\bar A_{IJ}=\mathrm{softmax}_J\big(\langle\bar q_I,\bar k_J\rangle/\sqrt{d_h}\big),
\end{equation}
and we define the relative relevance $r_{IJ}=\bar A_{IJ}/\max_{J'}\bar A_{IJ'}\in(0,1]$, with $r_{II}=1$ so that relations between siblings are protected. With $\bar q=(1-\rho)/2$ the uniform removal rate and $w_{IJ}=1-r_{IJ}+\varepsilon$, the guided removal probability of the child relation $(i,j)$ is
\begin{equation}\label{eq:guidedq}
q^{\mathrm G}_{ij}=\min\Big(\bar q\,\frac{w_{\pi(i)\pi(j)}}{\frac1N\sum_{j'}w_{\pi(i)\pi(j')}},\;q_{\max}\Big),
\end{equation}
where the average runs over the patch keys of row $i$. Before clipping, the average removal rate of every row equals $\bar q$, as in NSA: only the \emph{allocation} of the noise changes. Relations involving the class token keep the uniform rate. During training, the guidance is introduced progressively, $q_{ij}=(1-\gamma_t)\,\bar q+\gamma_t\,q^{\mathrm G}_{ij}$ with $\gamma_t$ increasing from $0$ to $1$, because parent attention is uninformative at initialization, and the removal probabilities are treated as constants (no gradient flows through them). Algorithm~\ref{alg:guided} details the sampling.

The parents judge their relations by their \emph{attention weights}~\eqref{eq:parentatt}, an imperfect indicator of influence~\cite{jain2019attention,wiegreffe2019attention}, but one computed at negligible cost at the coarse scale; a judge that follows the noise operator itself (Proposition~\ref{prop:headinf}) is compared in Section~\ref{sec:exp-judge} in the appendix, and the attention-based judge is both cheaper and more accurate with sparse attention. NSA-H also differs from an attention-guided DropKey, in which each relation would be removed according to its own attention weight: its probabilities are set at the scale of the parents, keep the average rate of NSA, and act through the consistency term, which weights the instability of each relation by its removal probability (Proposition~\ref{prop:hetero}).

The effect of the guidance follows from the extension of Proposition~\ref{prop:softmax} to non-uniform removal.

\begin{proposition}[Instability under non-uniform removal]\label{prop:hetero}
Under the setting of Proposition~\ref{prop:softmax}, let each relation $j\ge1$ be removed independently with probability $q_j$, and let $q_{\max}=\max_jq_j$. As $q_{\max}\to0$,
\begin{equation}\label{eq:hetero}
\E\big\|o(m)-\bar o\big\|^2=\sum_{j\ge1}q_j\Big(\frac{a_j}{1-a_j}\Big)^2\big\|v_j-\bar o\big\|^2+O(q_{\max}^2).
\end{equation}
\end{proposition}
\begin{IEEEproof}
Exactly relation $j$ is removed with probability $q_j\prod_{k\neq j}(1-q_k)=q_j+O(q_{\max}^2)$, in which case $o-\bar o=a_j(\bar o-v_j)/(1-a_j)$ as in the proof of Proposition~\ref{prop:softmax}. Two or more removals occur with probability $O(q_{\max}^2)$, and $\|o-\bar o\|$ is bounded.
\end{IEEEproof}

In~\eqref{eq:hetero}, the cost of attention mass $a_j$ is weighted by $q_j$. For a fixed average removal rate, the stability term therefore penalizes attention placed on relations with large $q_j$, those that the parent level deems irrelevant, more than attention placed on protected relations. As in the uniform case, a query that attends only to itself remains perfectly stable; but the guided distribution also makes attention to protected relations nearly free, so that the model can be stable while exchanging information with the tokens that its parents deem relevant. Unlike the entropy penalty, the guidance adds no explicit reward for attending to oneself: it steers attention \emph{among} the non-self relations. The guided distribution can replace $N_\rho(\one)$ in either form of the objective; in the two-pass form~\eqref{eq:loss2p}, both masks are drawn from it independently.

\emph{When can parents guide?} The guided probabilities are computed at the scale of the parents: all relations between the children of two parents $I$ and $J$ receive the same removal probability. The guidance can therefore act on the part of the attention that is constant over pairs of parents, but not on its variations within such pairs. Let $A$ be the patch-to-patch block of an attention matrix at the anchor, let $\Pi$ replace each entry $A_{ij}$ by the mean of $A$ over the block $\mathcal C(\pi(i))\times\mathcal C(\pi(j))$, and let $R=A-\Pi(A)$. Since $\Pi$ is an orthogonal projection, $\|A\|_F^2=\|\Pi(A)\|_F^2+\|R\|_F^2$, and we define the \emph{fine-relation index}
\begin{equation}\label{eq:eta}
\eta=\E\big[\|R\|_F^2/\|A\|_F^2\big]\in[0,1],
\end{equation}
averaged over images, layers, and heads. When $\eta$ is small, most of the structure of attention is visible at the scale of the parents, where the guidance acts; when $\eta$ is large, it lies within pairs of parents, where all child relations are treated alike. We therefore expect the guidance to help more when $\eta$ is small. This is a heuristic prediction rather than a theorem; Section~\ref{sec:exp-twopass} tests it on three datasets.

The same projection makes this statement exact at the level of the first-order instability~\eqref{eq:hetero}. Fix a query $i$, let $c_j=\big(a_j/(1-a_j)\big)^2\|v_j-\bar o\|^2$ be the first-order cost of removing relation $j\neq i$, and let $\Pi_i$ replace $c_j$ by the mean of $c$ over the children of $\pi(j)$, the query itself excluded.

\begin{corollary}[What the parents can steer]\label{cor:steer}
Under the setting of Proposition~\ref{prop:hetero}, assume that the removal probabilities of the relations of query $i$ are constant over the children of each parent, $q_j=\tilde q_{\pi(j)}$ for $j\neq i$, as in~\eqref{eq:guidedq} before clipping. Then $c=\Pi_ic+R_c$ with $\langle\Pi_ic,R_c\rangle=0$, and
\begin{equation}\label{eq:steer}
\sum_{j\neq i}q_j\,c_j=\sum_{j\neq i}q_j\,(\Pi_ic)_j .
\end{equation}
\end{corollary}
\begin{IEEEproof}
On the relations $j\neq i$, $\Pi_i$ is the orthogonal projection onto the vectors that are constant over the children of each parent, so $R_c=c-\Pi_ic$ is orthogonal to its range. The vector $q$ belongs to this range, hence $\langle q,R_c\rangle=0$, which is~\eqref{eq:steer}.
\end{IEEEproof}

In the terms of the parent--child metaphor, each child's cost splits into the part it inherits from its parent, $\Pi_ic$, and a part of its own, $R_c$, orthogonal to the first. To first order, guided noise rewards or penalizes only the inherited part: the variations of the cost among the children of a parent are invisible to it, however the parents allocate the noise. The fine-relation index $\eta$ measures the same orthogonal share for the attention weights themselves; its analogue for the costs, the share $\|R_c\|^2/\|c-\bar c\|^2$ of the variation of the cost that lies within parents, is measured in Section~\ref{sec:exp-twopass}.

\begin{algorithm}[!t]
\caption{Training Step of NSA, NSA-C, and NSA-H (Anchored Form; the Two-Pass Form~\eqref{eq:loss2p} Replaces Line~2 by a Second Noised Pass)}\label{alg:nsa}
\begin{algorithmic}[1]
\REQUIRE batch $\{(x_b,y_b)\}_{b=1}^B$; noise parameter $\rho$; weights $\lambda,\beta$; mask mode $\in\{\textsc{uniform},\textsc{guided}\}$; training progress $t\in[0,1]$; warm-up fractions $\tau_\beta,\tau_\gamma$
\STATE $(\tilde x_b,\tilde y_b)\gets$ data augmentation, then Mixup or CutMix with soft, smoothed targets
\STATE $P_b\gets F_{\tilde x_b}(\one)$ \hfill\COMMENT{clean pass}
\IF{NSA-C}
\STATE record $\bar H_{\mathrm{ns},b}$, the non-self entropy of layers $\ell\ge L/2$
\ENDIF
\IF{mode $=$ \textsc{uniform}}
\STATE $m'_b\sim N_\rho(\one)$: remove each relation $(\ell,h,i,j)$, $i\neq j$, with probability $(1-\rho)/2$
\ELSE
\STATE $\gamma_t\gets\min(1,t/\tau_\gamma)$; draw $m'_b$ with Algorithm~\ref{alg:guided} in every layer and head
\ENDIF
\STATE $Q_b\gets F_{\tilde x_b}(m'_b)$ \hfill\COMMENT{noisy pass, masked softmax~\eqref{eq:masked}}
\STATE $\beta_t\gets\beta\min(1,t/\tau_\beta)$ (and $\beta_t=0$ unless NSA-C)
\STATE $\mathcal L\gets\frac1B\sum_b\big[\CE(P_b,\tilde y_b)+\lambda\,\KLs(P_b,Q_b)+\beta_t\,\bar H_{\mathrm{ns},b}\big]$
\STATE update $\theta$ with AdamW using $\nabla_\theta\mathcal L$ (gradients flow through both passes)
\end{algorithmic}
\end{algorithm}

\begin{algorithm}[!t]
\caption{Guided Mask Sampling for One Head (NSA-H)}\label{alg:guided}
\begin{algorithmic}[1]
\REQUIRE patch queries and keys $\{q_i,k_i\}$; parent map $\pi$; $\bar q=(1-\rho)/2$; guidance level $\gamma_t$; $\varepsilon$, $q_{\max}$
\STATE $\bar q_I\gets\mathrm{mean}_{i\in\mathcal C(I)}\,q_i$, \ $\bar k_I\gets\mathrm{mean}_{i\in\mathcal C(I)}\,k_i$ for every parent $I$
\STATE $\bar A\gets\mathrm{softmax}(\bar Q\bar K^\top/\sqrt{d_h})$ \hfill\COMMENT{no gradient}
\STATE $r_{IJ}\gets\bar A_{IJ}/\max_{J'}\bar A_{IJ'}$; \ $r_{II}\gets1$; \ $w_{IJ}\gets1-r_{IJ}+\varepsilon$
\FOR{every child relation $(i,j)$ between patch tokens}
\STATE $q^{\mathrm G}_{ij}\gets\min\big(\bar q\,w_{\pi(i)\pi(j)}/\mathrm{mean}_{j'}\,w_{\pi(i)\pi(j')},\,q_{\max}\big)$
\STATE $q_{ij}\gets(1-\gamma_t)\,\bar q+\gamma_t\,q^{\mathrm G}_{ij}$
\ENDFOR
\STATE $q_{ij}\gets\bar q$ for relations involving the class token
\STATE draw $m'_{ij}=-1$ with probability $q_{ij}$, independently; set $m'_{ii}=+1$
\RETURN $m'$
\end{algorithmic}
\end{algorithm}

\subsection{Noisy Influence of Attention Heads}
Restricting the noise to the relations of a single head defines its \emph{noisy influence}, the expected change of the prediction when only these relations are perturbed. To first order, it equals the sensitivity of the prediction to the individual relations of the head at the anchor (Proposition~\ref{prop:headinf}); unlike gradient importance~\cite{michel2019sixteen}, it measures finite perturbations, and unlike confidence~\cite{voita2019analyzing}, it does not rely on attention magnitudes. Its definition, estimation, and use for pruning are given in Section~\ref{sec:supp-headinf} in the appendix.

% ===========================================================================
\section{Experiments}\label{sec:exp}
This section reports a study with three seeds per method and dataset on a ViT trained from scratch with a standard augmentation recipe (Sections~\ref{sec:setup}--\ref{sec:exp-other}), including the comparison of the anchored and two-pass forms of consistency (Section~\ref{sec:exp-twopass}), followed by the fine-tuning of pretrained backbones on Pascal VOC (Section~\ref{sec:exp-pretrained}) and of DeiT-S on ImageNet-1K (Section~\ref{sec:exp-imagenet}).

\subsection{Experimental Setup}\label{sec:setup}
\emph{Data.} CIFAR-10 and CIFAR-100~\cite{krizhevsky2009learning} contain $50{,}000$ training and $10{,}000$ test images of size $32\times32$, with $10$ and $100$ classes. Tiny-ImageNet~\cite{le2015tiny} contains $100{,}000$ training images of size $64\times64$ in $200$ classes; we report results on its $10{,}000$ validation images.

\emph{Model.} We use a ViT with embedding dimension $384$, $L=7$ layers, $H=6$ heads, MLP ratio $4$, pre-normalization, learned positional embeddings, and a class token. The patch size is $4$ on CIFAR and $8$ on Tiny-ImageNet, so that every image yields $N=64$ patch tokens, and the model has $12.5$M parameters.

\emph{Training.} All variants share the same recipe: AdamW~\cite{loshchilov2019decoupled} with learning rate $10^{-3}$ and weight decay $0.05$ (not applied to biases, normalization parameters, positional embeddings, and class and register tokens), batch size $512$, $100$ epochs with $5$ warm-up epochs and cosine decay, label smoothing $0.1$~\cite{szegedy2016rethinking}, stochastic depth $0.1$~\cite{huang2016deep}, gradient clipping at $1$, random crops with reflection padding and horizontal flips, RandAugment~\cite{cubuk2020randaugment} with two operations of magnitude $9$, and Mixup~\cite{zhang2018mixup} ($\alpha=0.8$) or CutMix~\cite{yun2019cutmix} ($\alpha=1$), one of the two with equal probability, on $80\%$ of the batches. Training uses bfloat16 mixed precision on a single NVIDIA L4 GPU; the runs of Section~\ref{sec:exp-twopass} use the same code and recipe on an L4 or an A100 GPU, also in bfloat16.

\emph{Methods.} \emph{Baseline}: standard training. \emph{Baseline ($2\times$)}: standard training for $200$ epochs, which matches the compute of the two forward passes of our objectives. \emph{Registers}: four register tokens~\cite{darcet2024registers}. \emph{DropKey}: cross-entropy on the masked pass with the same mask distribution as NSA~\cite{li2023dropkey}. \emph{NSA}: objective~\eqref{eq:loss} with $\rho=0.8$, $\lambda=1$, and $\beta=0$. \emph{NSA-C}: NSA with $\beta=0.005$, the non-self entropy of the four upper layers, and $\beta_t$ increased linearly over the first $30\%$ of training. \emph{NSA-H}: NSA with the guided distribution of Section~\ref{sec:nsah}, $2\times2$ parents (sixteen parents of four children), $\varepsilon=0.05$, $q_{\max}=0.9$, and guidance increased linearly over the first $20\%$ of training. \emph{NSA ($2\times$)}: NSA trained for $200$ epochs, which matches the number of epochs, not the compute, of Baseline ($2\times$). \emph{R-Drop + DropKey}: the two-pass objective~\eqref{eq:loss2p} with $\mathcal D=N_\rho(\one)$, $\rho=0.8$, and $\lambda=1$. \emph{R-Drop + NSA-H}: the same objective with the guided distribution and the settings of NSA-H. The two-pass objectives have the cost of NSA. No hyperparameter was tuned: all values were fixed before the experiments.

\emph{Protocol.} Every method is trained with seeds $0$, $1$, and $2$ on every dataset ($72$ runs), and we report the mean and the standard deviation over seeds. Comparisons between two methods use the paired difference over seeds and a two-sided paired $t$-test; with three seeds, this test has little power, so we report the per-seed differences when they matter and do not claim significance for differences below about one point. The two-pass objectives were trained in a second study, with seeds $0$ to $4$ on CIFAR-100 and seeds $0$ and $1$ on CIFAR-10 and Tiny-ImageNet; their comparison uses the paired difference over these seeds, and the ablation of Section~\ref{sec:exp-twopass} uses seeds $0$ to $2$. The sensitivity-based judge (the appendix) is an ablation run with seed $0$ only.

\emph{Analysis.} We report the accuracy with full attention (clean), under random relation removal ($m'\sim N_\rho(\one)$, three mask draws; at $\rho=0.2$, $40\%$ of the relations are removed), and with top-$k$ attention, where each query keeps only its $k$ largest scores before the softmax, as well as the mean attention entropy at the anchor, on the full test set. Head importance and pruning use the first $2{,}000$ test images (Section~\ref{sec:supp-headinf} in the appendix).

\begin{table*}[!t]
\caption{Top-1 Accuracy (\%), Mean $\pm$ Standard Deviation Over Three Seeds (Two-Pass Objectives: Five Seeds on CIFAR-100, Two on CIFAR-10 and Tiny-ImageNet): With Full Attention (Clean), With $40\%$ of the Relations Removed at Random ($\rho=0.2$), and When Each Query Keeps Only Its $k$ Strongest Relations (Top-$k$). First Block: Cost of One Forward Pass Per Step for $100$ Epochs; Second Block: Twice That Cost; Third Block: Four Times That Cost. Best Value of the First Two Blocks in Bold.}
\label{tab:main}
\centering
\footnotesize
\setlength{\tabcolsep}{1.6pt}
\begin{tabular}{@{}l cccc c cccc c cccc@{}}
\toprule
& \multicolumn{4}{c}{CIFAR-10} && \multicolumn{4}{c}{CIFAR-100} && \multicolumn{4}{c}{Tiny-ImageNet}\\
\cmidrule{2-5}\cmidrule{7-10}\cmidrule{12-15}
Method & Clean & $\rho{=}0.2$ & Top-4 & Top-8 && Clean & $\rho{=}0.2$ & Top-4 & Top-8 && Clean & $\rho{=}0.2$ & Top-4 & Top-8\\
\midrule
Baseline & 84.73{\tiny$\pm${2.32}} & 82.59{\tiny$\pm${2.09}} & 76.78{\tiny$\pm${1.03}} & 81.33{\tiny$\pm${2.10}} &  & 63.96{\tiny$\pm${0.36}} & 59.92{\tiny$\pm${0.39}} & 46.78{\tiny$\pm${1.18}} & 55.73{\tiny$\pm${1.09}} &  & 50.25{\tiny$\pm${0.51}} & 46.01{\tiny$\pm${0.72}} & 29.77{\tiny$\pm${1.03}} & 39.32{\tiny$\pm${0.56}}\\
Registers~\cite{darcet2024registers} & 86.82{\tiny$\pm${1.17}} & 84.35{\tiny$\pm${1.08}} & 77.94{\tiny$\pm${0.67}} & 82.94{\tiny$\pm${0.78}} &  & 62.92{\tiny$\pm${0.71}} & 58.75{\tiny$\pm${0.56}} & 46.42{\tiny$\pm${1.07}} & 55.01{\tiny$\pm${0.62}} &  & 49.50{\tiny$\pm${0.19}} & 45.14{\tiny$\pm${0.36}} & 28.98{\tiny$\pm${0.61}} & 38.37{\tiny$\pm${0.49}}\\
DropKey~\cite{li2023dropkey} & 83.03{\tiny$\pm${5.47}} & 81.56{\tiny$\pm${5.12}} & 77.06{\tiny$\pm${4.32}} & 80.35{\tiny$\pm${5.10}} &  & 63.52{\tiny$\pm${0.51}} & 60.86{\tiny$\pm${0.20}} & 51.80{\tiny$\pm${0.98}} & 58.26{\tiny$\pm${0.77}} &  & 49.72{\tiny$\pm${0.40}} & 46.91{\tiny$\pm${0.57}} & 36.98{\tiny$\pm${0.71}} & 43.24{\tiny$\pm${0.29}}\\
\midrule
Baseline ($2\times$) & \textbf{90.82}{\tiny$\pm${1.45}} & 88.39{\tiny$\pm${1.55}} & 79.14{\tiny$\pm${1.94}} & 85.92{\tiny$\pm${1.94}} &  & 67.34{\tiny$\pm${0.70}} & 63.13{\tiny$\pm${0.47}} & 43.24{\tiny$\pm${1.20}} & 56.49{\tiny$\pm${0.49}} &  & 52.96{\tiny$\pm${0.46}} & 48.41{\tiny$\pm${0.81}} & 26.30{\tiny$\pm${0.30}} & 38.39{\tiny$\pm${0.61}}\\
NSA (ours) & 89.73{\tiny$\pm${0.31}} & 88.15{\tiny$\pm${0.04}} & 81.63{\tiny$\pm${0.41}} & 86.43{\tiny$\pm${0.47}} &  & 66.61{\tiny$\pm${0.56}} & 64.16{\tiny$\pm${0.64}} & 51.77{\tiny$\pm${0.93}} & 59.69{\tiny$\pm${0.85}} &  & 53.66{\tiny$\pm${0.21}} & 50.93{\tiny$\pm${0.09}} & 37.63{\tiny$\pm${0.71}} & 45.92{\tiny$\pm${0.27}}\\
NSA-C (ours) & 88.60{\tiny$\pm${0.29}} & 87.06{\tiny$\pm${0.19}} & 82.15{\tiny$\pm${0.59}} & 85.88{\tiny$\pm${0.25}} &  & 66.09{\tiny$\pm${0.11}} & 63.37{\tiny$\pm${0.24}} & 51.98{\tiny$\pm${0.44}} & 59.33{\tiny$\pm${0.37}} &  & 52.81{\tiny$\pm${0.39}} & 50.19{\tiny$\pm${0.28}} & 37.30{\tiny$\pm${0.47}} & 45.10{\tiny$\pm${0.55}}\\
NSA-H (ours) & 89.35{\tiny$\pm${0.38}} & 87.85{\tiny$\pm${0.23}} & 81.88{\tiny$\pm${0.32}} & 86.26{\tiny$\pm${0.03}} &  & 66.90{\tiny$\pm${0.60}} & 64.13{\tiny$\pm${0.58}} & 53.24{\tiny$\pm${0.96}} & 60.86{\tiny$\pm${1.00}} &  & 53.24{\tiny$\pm${0.51}} & 50.79{\tiny$\pm${0.21}} & 38.34{\tiny$\pm${0.35}} & 46.30{\tiny$\pm${0.42}}\\
R-Drop + DropKey & 90.17{\tiny$\pm${0.00}} & 89.17{\tiny$\pm${0.16}} & 83.62{\tiny$\pm${0.18}} & \textbf{87.68}{\tiny$\pm${0.04}} &  & 68.05{\tiny$\pm${0.31}} & 66.20{\tiny$\pm${0.34}} & 56.91{\tiny$\pm${0.30}} & 63.09{\tiny$\pm${0.23}} &  & 53.98{\tiny$\pm${0.26}} & 52.14{\tiny$\pm${0.03}} & 42.02{\tiny$\pm${0.04}} & 48.78{\tiny$\pm${0.37}}\\
R-Drop + NSA-H (ours) & 90.14{\tiny$\pm${0.06}} & \textbf{89.18}{\tiny$\pm${0.14}} & \textbf{83.68}{\tiny$\pm${0.59}} & 87.58{\tiny$\pm${0.35}} &  & \textbf{68.28}{\tiny$\pm${0.44}} & \textbf{66.50}{\tiny$\pm${0.43}} & \textbf{57.56}{\tiny$\pm${0.49}} & \textbf{63.76}{\tiny$\pm${0.27}} &  & \textbf{54.32}{\tiny$\pm${0.44}} & \textbf{52.28}{\tiny$\pm${0.40}} & \textbf{43.20}{\tiny$\pm${1.12}} & \textbf{49.43}{\tiny$\pm${1.20}}\\
\midrule
NSA ($2\times$, ours) & 92.85{\tiny$\pm${0.55}} & 91.59{\tiny$\pm${0.58}} & 83.03{\tiny$\pm${1.15}} & 89.02{\tiny$\pm${1.01}} &  & 70.12{\tiny$\pm${0.48}} & 67.82{\tiny$\pm${0.52}} & 52.26{\tiny$\pm${1.10}} & 62.34{\tiny$\pm${0.52}} &  & 56.10{\tiny$\pm${0.17}} & 54.19{\tiny$\pm${0.10}} & 38.94{\tiny$\pm${0.60}} & 48.66{\tiny$\pm${0.34}}\\
\bottomrule
\end{tabular}
\end{table*}

\begin{table*}[!t]
\caption{Paired Differences Over Three Seeds (Percentage Points). $^\ast$: $p<0.05$, Two-Sided Paired $t$-Test.}
\label{tab:tests}
\centering
\footnotesize
\setlength{\tabcolsep}{3.0pt}
\begin{tabular}{@{}l l ccc c ccc c ccc@{}}
\toprule
& & \multicolumn{3}{c}{CIFAR-10} && \multicolumn{3}{c}{CIFAR-100} && \multicolumn{3}{c}{Tiny-ImageNet}\\
\cmidrule{3-5}\cmidrule{7-9}\cmidrule{11-13}
Difference & Comparison & Clean & $\rho{=}0.2$ & Top-4 && Clean & $\rho{=}0.2$ & Top-4 && Clean & $\rho{=}0.2$ & Top-4\\
\midrule
NSA $-$ Baseline ($2\times$) & equal compute & $-1.09$ & $-0.24$ & $+2.49$ &  & $-0.73$ & $+1.04$ & $+8.53^{\ast}$ &  & $+0.70$ & $+2.53^{\ast}$ & $+11.33^{\ast}$\\
NSA-H $-$ Baseline ($2\times$) & equal compute & $-1.47$ & $-0.53$ & $+2.74$ &  & $-0.44$ & $+1.00$ & $+10.00^{\ast}$ &  & $+0.28$ & $+2.38$ & $+12.04^{\ast}$\\
NSA ($2\times$) $-$ Baseline ($2\times$) & equal epochs & $+2.03$ & $+3.21$ & $+3.89$ &  & $+2.78^{\ast}$ & $+4.70^{\ast}$ & $+9.02^{\ast}$ &  & $+3.14^{\ast}$ & $+5.78^{\ast}$ & $+12.64^{\ast}$\\
NSA-H $-$ NSA & same cost & $-0.38$ & $-0.30$ & $+0.25^{\ast}$ &  & $+0.29$ & $-0.04$ & $+1.47^{\ast}$ &  & $-0.42$ & $-0.14$ & $+0.71$\\
Baseline ($2\times$) $-$ Baseline & longer training & $+6.09^{\ast}$ & $+5.80^{\ast}$ & $+2.36$ &  & $+3.38^{\ast}$ & $+3.21^{\ast}$ & $-3.55^{\ast}$ &  & $+2.71^{\ast}$ & $+2.40^{\ast}$ & $-3.47^{\ast}$\\
\bottomrule
\end{tabular}
\end{table*}

\begin{figure*}[!t]
\centering
\includegraphics[width=\textwidth]{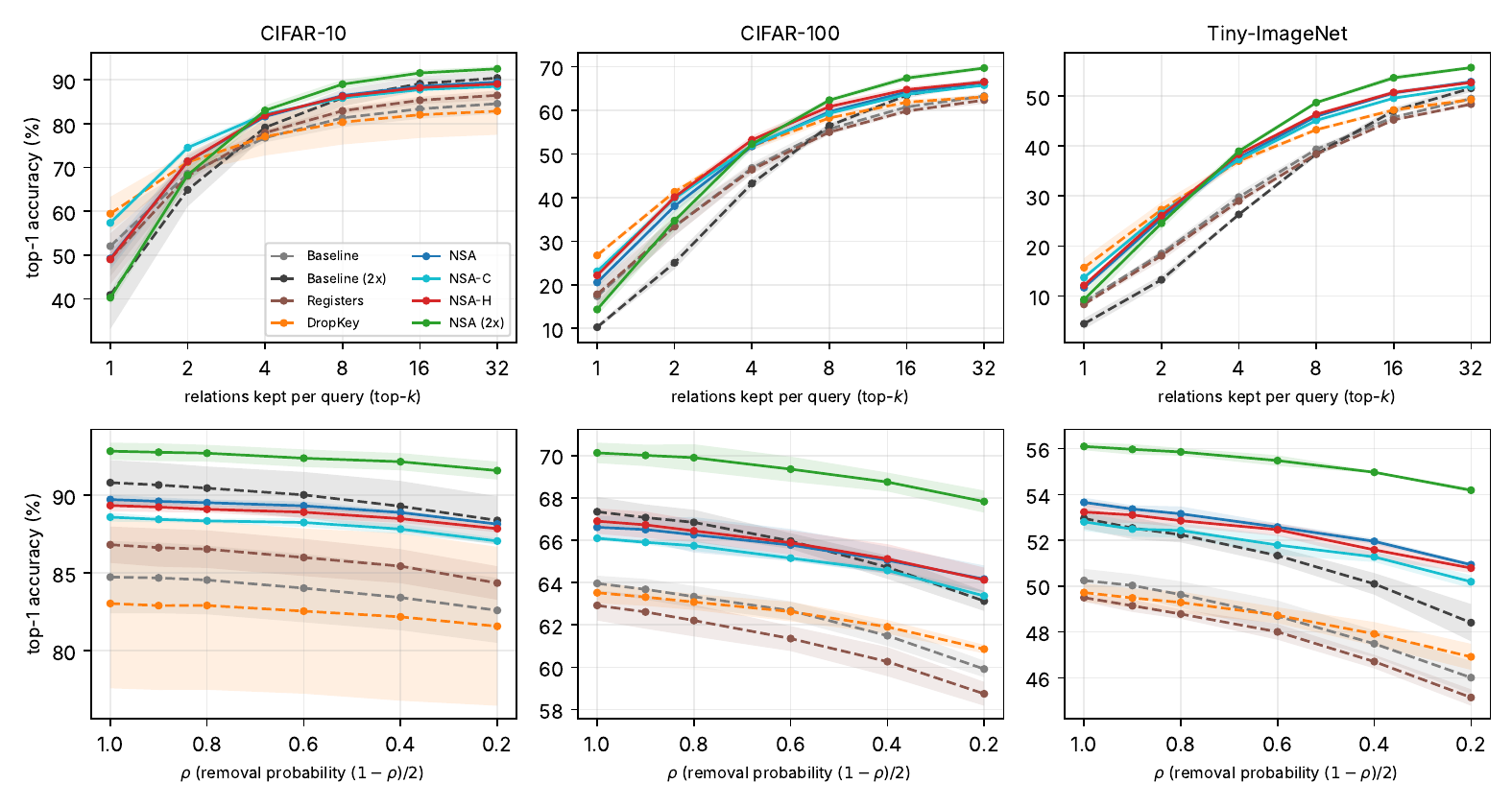}
\caption{Accuracy when attention is sparsified, mean over three seeds (shaded: $\pm$ one standard deviation). Top: each query keeps only its $k$ strongest relations. Bottom: each relation is removed at random with probability $(1-\rho)/2$. Solid lines: our objectives; dashed lines: comparison methods. The compute-matched baseline is accurate with full attention but degrades fastest when attention is sparsified.}
\label{fig:sparse}
\end{figure*}

\subsection{Accuracy and Compute}\label{sec:exp-acc}
NSA and NSA-H improve the clean accuracy of the baseline on the three datasets (Table~\ref{tab:main}): NSA by $5.00$, $2.65$, and $3.41$ points on CIFAR-10, CIFAR-100, and Tiny-ImageNet, and NSA-H by $4.61$, $2.94$, and $2.99$ points; the improvements are significant on CIFAR-100 and Tiny-ImageNet ($p\le0.03$) and positive for every seed on CIFAR-10, where the baseline itself varies by more than four points across seeds. Register tokens improve the baseline by $2.09$ points on CIFAR-10 but lower it on CIFAR-100 and Tiny-ImageNet, and DropKey does not improve it on any dataset. Since DropKey uses the same masks as NSA, the masks alone do not explain the improvement: it comes from the consistency term. Section~\ref{sec:exp-twopass} shows that the consistency is even more effective between two masked passes than between the clean and a masked pass.

The compute-matched baseline is a strong control: with RandAugment, Mixup, and CutMix, $100$ epochs undertrain the baseline, and doubling the training length improves it by $6.09$, $3.38$, and $2.71$ points. At equal compute, NSA is $1.09$ and $0.73$ points below it on CIFAR-10 and CIFAR-100 and $0.70$ points above it on Tiny-ImageNet (Table~\ref{tab:tests}); on Tiny-ImageNet, NSA is ahead for each of the three seeds. The cost of our objective in full-attention accuracy thus shrinks with the difficulty of the task and is reversed on the hardest dataset. At equal number of epochs, NSA ($2\times$) is more accurate than Baseline ($2\times$) on the three datasets, by $2.03$, $2.78$, and $3.14$ points, with $p<0.01$ on CIFAR-100 and Tiny-ImageNet; on CIFAR-100, the per-seed differences are $2.70$, $2.41$, and $3.23$ points. NSA therefore continues to benefit from longer training, as the baseline does.

\subsection{Sparse Attention and Relation Removal}\label{sec:exp-sparse}
The main effect of our objectives appears when attention is sparsified (Fig.~\ref{fig:sparse}). With the four strongest relations per query, NSA-H is $2.74$, $10.00$, and $12.04$ points more accurate than the compute-matched baseline, and NSA $2.49$, $8.53$, and $11.33$ points; on CIFAR-100 and Tiny-ImageNet, these differences are significant and hold for every seed. Relative to its own clean accuracy, the compute-matched baseline retains $87.1\%$, $64.2\%$, and $49.7\%$ of its accuracy with top-4 attention, NSA $91.0\%$, $77.7\%$, and $70.1\%$, and NSA-H $91.6\%$, $79.6\%$, and $72.0\%$. This difference is not explained by a more concentrated attention: the mean attention entropy of NSA is the same as that of the compute-matched baseline on CIFAR-10 ($3.42$ vs.\ $3.41$ nats) and slightly lower on CIFAR-100 and Tiny-ImageNet ($3.64$ vs.\ $3.67$ and $3.72$ vs.\ $3.79$). At equal entropy, the two models distribute the information differently: NSA places more of it in its strongest relations, which is what top-$k$ attention keeps. DropKey has a high retention ($92.8\%$, $81.5\%$, and $74.4\%$), but from a clean accuracy $3$ to $7$ points lower than NSA.

Random relation removal gives the same picture. At $\rho=0.2$, where $40\%$ of the relations are removed, the compute-matched baseline loses $2.43$, $4.22$, and $4.55$ points, NSA $1.58$, $2.45$, and $2.72$ points, and NSA ($2\times$) $1.25$, $2.30$, and $1.91$ points. At equal compute, NSA is more accurate than the compute-matched baseline under this perturbation by $1.04$ and $2.53$ points on CIFAR-100 and Tiny-ImageNet and $0.24$ points less accurate on CIFAR-10.

\subsection{Longer Training Spreads Attention}\label{sec:exp-durmain}
Doubling the training of the baseline improves its full-attention accuracy on the three datasets but \emph{lowers} its top-4 accuracy on CIFAR-100 and Tiny-ImageNet, by $3.55$ and $3.47$ points ($p=0.008$ and $p=0.018$, every seed), and raises its mean attention entropy from $3.48$ to $3.67$ and from $3.72$ to $3.79$ nats. Doubling the training of NSA improves its top-4 accuracy on the three datasets ($+1.40$, $+0.49$, and $+1.31$ points) while its entropy stays nearly constant (Fig.~\ref{fig:duration} in the appendix). Longer standard training therefore improves the model by spreading the useful information over more relations, so that its strongest relations carry a smaller share of it; with the consistency objective, the model improves without this dilution. \emph{At equal compute, NSA gives up some accuracy when the model sees all relations on the two easier datasets, but it produces an attention that remains accurate when it is made sparse, when relations are removed, or when heads are pruned.}

\subsection{Stability Across Seeds}\label{sec:exp-seeds}
Our objectives are also the least sensitive to the random seed (Fig.~\ref{fig:seeds} in the appendix). The standard deviation of the clean accuracy over seeds is $0.31$, $0.56$, and $0.21$ points for NSA and $0.38$, $0.60$, and $0.51$ for NSA-H, against $2.32$, $0.36$, and $0.51$ for the baseline and $1.45$, $0.70$, and $0.46$ for the compute-matched baseline. DropKey is the least stable method: on CIFAR-10, one of its three runs reaches only $76.79\%$, against $86.95\%$ and $85.36\%$ for the two others, and its attention entropy falls to $1.13$ nats in that run, against $3.42$ for NSA. DropKey trains the model only on masked passes, without a consistency term. The anchor is not what makes NSA stable: R-Drop + DropKey, which has no clean pass, varies by $0.31$ points over five seeds on CIFAR-100 and by less than $0.3$ points over two seeds on CIFAR-10 and Tiny-ImageNet. We therefore attribute the stability across seeds to the consistency term.

\subsection{Hierarchical Guidance (NSA-H)}\label{sec:exp-nsah}
At the same cost, NSA-H is more accurate than NSA with top-4 attention on the three datasets, by $0.25$, $1.47$, and $0.71$ points. On CIFAR-10 and CIFAR-100, the difference is positive for every seed ($0.33$, $0.28$, $0.15$ and $1.13$, $2.15$, $1.14$ points; $p=0.042$ and $p=0.049$); on Tiny-ImageNet, it is positive for two seeds out of three ($1.58$, $-0.46$, $1.00$). With top-8 attention, NSA-H is $1.18$ points more accurate than NSA on CIFAR-100 ($p=0.049$). Its clean accuracy and its robustness to random removal are within $0.5$ point of those of NSA, and its mean entropy is the same ($3.42$, $3.61$, and $3.72$ nats against $3.42$, $3.64$, and $3.72$). Consistently with Proposition~\ref{prop:hetero}, the guidance does not make attention more concentrated overall; it changes \emph{which} relations carry the information, so that more of it is held by the strongest ones. The gain is regular but modest. The parent attention increases the training time by about $8\%$ relative to NSA ($61.7$ vs.\ $57.3$ minutes on CIFAR-10, $125.1$ vs.\ $116.5$ on Tiny-ImageNet). A parent judge based on the sensitivity of the loss instead of attention weights is not better with sparse attention and costs about $34\%$ more training time (Section~\ref{sec:exp-judge} in the appendix).

\subsection{Two-Pass Consistency and Guided Noise}\label{sec:exp-twopass}
\emph{Anchored versus two-pass consistency.} At the same cost and when training from scratch, the two-pass objective is more accurate than NSA on every dataset and every measure of Table~\ref{tab:main}. R-Drop + DropKey exceeds NSA by $0.44$, $1.44$, and $0.32$ points with full attention on CIFAR-10, CIFAR-100, and Tiny-ImageNet, and by $1.99$, $5.14$, and $4.39$ points with top-4 attention. It also removes most of the cost in full-attention accuracy relative to the compute-matched baseline: it is $0.65$ points below Baseline ($2\times$) on CIFAR-10 and $0.71$ and $1.02$ points above it on CIFAR-100 and Tiny-ImageNet, whereas NSA was $1.09$ and $0.73$ points below it on the first two. With top-4 attention, it is $4.48$, $13.67$, and $15.72$ points more accurate than the compute-matched baseline. These comparisons are between means over different sets of seeds; the comparisons below are paired. The two-pass objective also transfers to other backbones trained from scratch: on compact versions ($12.5$~M parameters) of CvT~\cite{wu2021cvt} and CaiT~\cite{touvron2021cait}, with one seed, it raises the top-4 accuracy of the backbone by $5$ to $12$ points (CvT-S: $+5.16$ on CIFAR-100 and $+11.51$ on Tiny-ImageNet; CaiT-S: $+9.55$ on CIFAR-100).

\begin{table*}[!t]
\caption{Ablation of the Consistency Objective on CIFAR-100: Top-1 Accuracy (\%), Mean $\pm$ Standard Deviation Over Seeds $0$--$2$ (NSA: Table~\ref{tab:main}; R-Drop + DropKey: Five Seeds), and Paired Difference With R-Drop + DropKey Over Seeds $0$--$2$ (Same Sign for the Three Seeds Unless Marked $^\circ$). All Objectives Use the Masks of NSA and Two Forward Passes.}
\label{tab:ablation}
\centering
\footnotesize
\setlength{\tabcolsep}{5pt}
\begin{tabular}{@{}l cc cccc@{}}
\toprule
Objective & CE on & KL between & Clean & $\rho{=}0.2$ & Top-4 & Top-8\\
\midrule
NSA & clean & clean, masked & 66.61{\tiny$\pm$0.56} & 64.16{\tiny$\pm$0.64} & 51.77{\tiny$\pm$0.93} & 59.69{\tiny$\pm$0.85}\\
Clean + DropKey & both & -- & 65.45{\tiny$\pm$0.19} & 62.17{\tiny$\pm$0.35} & 49.75{\tiny$\pm$0.37} & 57.91{\tiny$\pm$0.35}\\
Clean + DropKey + KL & both & clean, masked & 67.94{\tiny$\pm$0.37} & 65.53{\tiny$\pm$0.20} & 52.55{\tiny$\pm$0.28} & 60.78{\tiny$\pm$0.37}\\
R-Drop + DropKey & both & masked, masked & 68.05{\tiny$\pm$0.31} & 66.20{\tiny$\pm$0.34} & 56.91{\tiny$\pm$0.30} & 63.09{\tiny$\pm$0.23}\\
\midrule
\multicolumn{3}{@{}l}{Clean + DropKey $-$ R-Drop + DropKey} & $-2.48$ & $-3.98$ & $-7.21$ & $-5.14$\\
\multicolumn{3}{@{}l}{Clean + DropKey + KL $-$ R-Drop + DropKey} & $+0.01^\circ$ & $-0.63$ & $-4.41$ & $-2.27$\\
\bottomrule
\end{tabular}
\end{table*}

Table~\ref{tab:ablation} separates the ingredients of the two-pass objective. Without the consistency term, training on a clean and a masked pass loses $2.48$ points with full attention and $7.21$ points with top-4 attention, for each of three seeds: the consistency term is essential. With the consistency term anchored at the clean pass, the full-attention accuracy is that of R-Drop + DropKey ($+0.01$ points; $0.00$, $+0.23$, and $-0.20$ for the three seeds), but the top-4 accuracy is $4.41$ points lower and the top-8 accuracy $2.27$ points lower, for every seed. Compared with NSA, which differs from it only by the absence of the cross-entropy on the masked pass, this anchored objective gains $1.33$ points with full attention but only $0.78$ and $1.09$ points with top-4 and top-8 attention. The ablation therefore assigns the two advantages of R-Drop + DropKey to two different changes: the cross-entropy on masked passes accounts for the gain in full-attention accuracy, and the replacement of the anchor by a second masked pass, which removes the bias term of Proposition~\ref{prop:biasvar}, for the gain with sparse attention.

\begin{table}[!t]
\caption{Guidance by Parents in the Two-Pass Objective: Fine-Relation Index $\eta$~\eqref{eq:eta} of R-Drop + DropKey ($2{,}000$ Test Images) and Paired Difference R-Drop + NSA-H $-$ R-Drop + DropKey (Percentage Points), Mean and Per-Seed Values in Brackets. CIFAR-100: Five Seeds, Two-Sided Paired $t$-Test.}
\label{tab:twopass}
\centering
\footnotesize
\setlength{\tabcolsep}{1.5pt}
\begin{tabular}{@{}l c cccc@{}}
\toprule
Dataset & $\eta$ & Clean & $\rho{=}0.2$ & Top-4 & Top-8\\
\midrule
CIFAR-10 & 0.43 & $-0.03$ & $+0.01$ & $+0.06$ & $-0.09$\\
 & & {\tiny[$-0.07,+0.01$]} & {\tiny[$+0.03,-0.00$]} & {\tiny[$-0.23,+0.35$]} & {\tiny[$-0.37,+0.18$]}\\
CIFAR-100 & 0.33 & $+0.23$ & $+0.30$ & $+0.64$ & $+0.67$\\
 & & {\tiny$p=0.32$} & {\tiny$p=0.20$} & {\tiny$4/5$, $p=0.06$} & {\tiny$5/5$, $p=0.004$}\\
Tiny-ImageNet & 0.30 & $+0.34$ & $+0.15$ & $+1.18$ & $+0.64$\\
 & & {\tiny[$+0.83,-0.16$]} & {\tiny[$+0.41,-0.11$]} & {\tiny[$+1.99,+0.36$]} & {\tiny[$+1.23,+0.06$]}\\
\bottomrule
\end{tabular}
\end{table}

\emph{Guidance in the two-pass objective.} Adding the guidance of parents to the two-pass objective changes neither its cost nor its full-attention accuracy, but it improves sparse attention on the two harder datasets (Table~\ref{tab:twopass}). On CIFAR-100, R-Drop + NSA-H is $0.67$ points more accurate than R-Drop + DropKey with top-8 attention, for each of five seeds ($p=0.004$), and $0.64$ points with top-4 attention, for four seeds out of five ($p=0.06$). On Tiny-ImageNet, the gain is $1.18$ points with top-4 attention and $0.64$ points with top-8 attention, positive for both seeds; with two seeds, we do not claim significance. On CIFAR-10, the guidance has no effect. Under random removal ($\rho=0.2$), the differences stay within $0.3$ points on every dataset and are not significant on CIFAR-100 ($p=0.20$): the guidance improves the selection of the strongest relations rather than the robustness to random removal, which the consistency term already provides. R-Drop + NSA-H is the most accurate method of equal cost on CIFAR-100 and Tiny-ImageNet for every measure of Table~\ref{tab:main}, and its top-4 accuracy exceeds that of the compute-matched baseline by $14.32$ and $16.90$ points. The guidance thus behaves as in the anchored form (Section~\ref{sec:exp-nsah}): a regular gain in sparse attention, of about one point, at an unchanged average noise.

\emph{Fine-relation index.} The size of the gain follows the fine-relation index $\eta$~\eqref{eq:eta} in reverse order. On CIFAR-10, $43\%$ of the energy of the patch-to-patch attention lies within pairs of parents, beyond the reach of the guidance, and the guidance does nothing; on CIFAR-100 and Tiny-ImageNet, this share falls to $33\%$ and $30\%$, and the gain grows. The index is a property of the task rather than of the objective: it is the same for R-Drop + DropKey and R-Drop + NSA-H ($0.429$ and $0.432$ on CIFAR-10, $0.328$ and $0.329$ on CIFAR-100). By layer, $\eta$ is largest in the intermediate layers ($0.50$ to $0.51$ on CIFAR-10, $0.40$ to $0.43$ on CIFAR-100) and smaller in the first and last layers. Three datasets are too few to establish a law; we present this ordering as an observation consistent with the analysis of Section~\ref{sec:nsah}, which suggests that a hierarchy with smaller parents, or parents adapted to the content, would be needed to guide the relations of the easier task.

\emph{What the parents can steer.} Corollary~\ref{cor:steer} bounds what any parent-level allocation can do. We measured, on the same $2{,}000$ test images and for every patch query, layer, and head, the share $\|R_c\|^2/\|c-\bar c\|^2$ of the variation of the first-order costs $c_j$ that lies within parents and is therefore invisible to the guidance. For R-Drop + DropKey, it is $0.64$ on CIFAR-10 (two seeds), $0.61$ on CIFAR-100 (three seeds), and $0.60$ on Tiny-ImageNet (one seed), and it is unchanged by the guidance ($0.64$, $0.61$, and $0.60$ for R-Drop + NSA-H). Two conclusions follow. First, the parents can steer only $36\%$ to $40\%$ of the variation of the costs, which is consistent with the modest size of the gains in Table~\ref{tab:twopass}: the guidance acts on the inherited part of the costs, and most of their variation belongs to the children themselves. Second, the share follows the same order as $\eta$, highest on CIFAR-10, where the guidance does not help, but the differences are small (four points between CIFAR-10 and Tiny-ImageNet) and CIFAR-100 and Tiny-ImageNet are nearly equal although their gains differ; as for $\eta$, we report this as an observation rather than a law.

\subsection{First-Order Analysis, Concentration, and Head Pruning}\label{sec:exp-other}
Three further results are detailed in the appendix. First, Proposition~\ref{prop:softmax} predicts the measured instability of the attention output: over the $336$ layers of all methods, datasets, and seeds $1$ and $2$, the median ratio of measured to predicted instability is $1.049$ at $q=0.05$ (Section~\ref{sec:exp-prop2}). Second, with the corrections of Remark~\ref{rem:degenerate}, the entropy penalty of NSA-C concentrates attention without collapse: the mean entropy falls from $3.42$, $3.64$, and $3.72$ nats for NSA to $1.96$, $2.27$, and $2.56$ nats, while the clean accuracy decreases by $1.13$, $0.52$, and $0.85$ points (Section~\ref{sec:exp-alloc}); an uncorrected penalty collapses, as predicted (Section~\ref{sec:exp-prelim}). Third, our models are the most prunable: after removing $40\%$ of the heads, NSA ($2\times$) is the most accurate model on the three datasets, and among models of equal cost NSA-C is the most accurate with its best criterion. Noisy influence, a weak criterion on the baselines, comes within $0.3$ to $2.2$ points of gradient importance on NSA, but gradient importance remains the better criterion overall (Section~\ref{sec:exp-pruning}).

\subsection{Pretrained Backbones: Classification, Visual Explanations, and Segmentation}\label{sec:exp-pretrained}
We now apply our objectives when fine-tuning three backbones pretrained on ImageNet-1K~\cite{deng2009imagenet}: DeiT-S~\cite{touvron2021deit} with global attention over $196$ patch tokens, Swin-T~\cite{liu2021swin} with attention restricted to windows of $7\times7=49$ tokens, and CrossViT-S~\cite{chen2021crossvit} with two branches of small and large patches.

\emph{Setup.} Each backbone (weights of \texttt{timm}~\cite{wightman2019timm}) is fine-tuned for multi-label classification on Pascal VOC 2012~\cite{everingham2010pascal} ($5{,}717$ training and $1{,}449$ validation images, $20$ classes) for $30$ epochs, with three seeds. NSA and NSA-H use the settings of Section~\ref{sec:setup} in every self-attention layer: within each window for Swin-T, where the parents are the $2\times2$ blocks of a window, and in both branches for CrossViT-S. We evaluate each model with full attention, with relations removed at random, and with top-$k$ attention, and we evaluate Grad-CAM~\cite{selvaraju2017gradcam} and Score-CAM~\cite{wang2020scorecam} maps against the ground-truth object masks with the mIoU, the pointing game~\cite{zhang2018topdown}, and the deletion and insertion scores~\cite{petsiuk2018rise}. A UPerNet segmentation head~\cite{xiao2018unified} is also trained on DeiT-S and Swin-T. The complete protocol is given in Section~\ref{sec:supp-pre} in the appendix.

\begin{table*}[!t]
\caption{Pretrained Backbones Fine-Tuned on Pascal VOC (Multi-Label Classification), Mean $\pm$ Standard Deviation Over Three Seeds: mAP (\%) With Full Attention, With $40\%$ of the Relations Removed ($\rho=0.2$), and With Top-$8$ Attention; mIoU (\%) of Grad-CAM (GC) With Full and Top-$k$ Attention, Pointing Game (PG), mIoU of Score-CAM (SC), Deletion (Del., Lower Is Better) and Insertion (Ins.) of Grad-CAM, and mIoU of Rollout (DeiT-S) or of Grad-CAM on the Parents (CrossViT-S, Large-Patch Branch). Best per Backbone in Bold; $^\ast$: Paired $t$-Test Against the Baseline, $p<0.05$.}
\label{tab:v5cls}
\centering
\footnotesize
\setlength{\tabcolsep}{1.5pt}
\begin{tabular}{@{}ll ccc cccc cc c@{}}
\toprule
& & \multicolumn{3}{c}{Classification (mAP)} & \multicolumn{4}{c}{Localization (mIoU, PG)} & \multicolumn{2}{c}{Faithfulness} & Rollout /\\
\cmidrule(lr){3-5}\cmidrule(lr){6-9}\cmidrule(lr){10-11}
Backbone & Method & Clean & $\rho{=}0.2$ & Top-8 & GC & GC top-$k$ & PG & SC & Del.$\downarrow$ & Ins.$\uparrow$ & parents\\
\midrule
DeiT-S & Baseline & 89.80{\tiny$\pm$0.18} & 84.60{\tiny$\pm$0.66} & 78.90{\tiny$\pm$1.03} & 41.81{\tiny$\pm$2.07} & 38.76{\tiny$\pm$1.86} & 84.86{\tiny$\pm$0.84} & 22.35{\tiny$\pm$0.31} & 0.30{\tiny$\pm$0.02} & \textbf{0.92}{\tiny$\pm$0.00} & \textbf{27.61}{\tiny$\pm$0.44}\\
 & NSA & 90.30$^{\ast}${\tiny$\pm$0.08} & \textbf{89.31}$^{\ast}${\tiny$\pm$0.06} & 87.72$^{\ast}${\tiny$\pm$0.21} & \textbf{47.97}$^{\ast}${\tiny$\pm$0.20} & \textbf{48.64}$^{\ast}${\tiny$\pm$0.76} & \textbf{86.18}{\tiny$\pm$0.31} & 27.15$^{\ast}${\tiny$\pm$0.30} & \textbf{0.23}$^{\ast}${\tiny$\pm$0.01} & 0.88$^{\ast}${\tiny$\pm$0.00} & 21.42$^{\ast}${\tiny$\pm$0.68}\\
 & NSA-H & \textbf{90.41}$^{\ast}${\tiny$\pm$0.15} & 89.15$^{\ast}${\tiny$\pm$0.06} & \textbf{87.85}$^{\ast}${\tiny$\pm$0.43} & 47.77$^{\ast}${\tiny$\pm$0.55} & 48.26$^{\ast}${\tiny$\pm$1.18} & 85.81{\tiny$\pm$0.35} & \textbf{27.55}$^{\ast}${\tiny$\pm$0.61} & \textbf{0.23}$^{\ast}${\tiny$\pm$0.01} & 0.88$^{\ast}${\tiny$\pm$0.00} & 22.27$^{\ast}${\tiny$\pm$0.08}\\
\midrule
Swin-T & Baseline & 90.95{\tiny$\pm$0.10} & 90.01{\tiny$\pm$0.16} & 90.28{\tiny$\pm$0.15} & 35.03{\tiny$\pm$0.11} & 32.54{\tiny$\pm$0.35} & 67.30{\tiny$\pm$1.16} & 19.86{\tiny$\pm$0.65} & 0.47{\tiny$\pm$0.02} & \textbf{0.92}{\tiny$\pm$0.01} & --\\
 & NSA & 91.20{\tiny$\pm$0.07} & \textbf{90.45}{\tiny$\pm$0.10} & 91.22$^{\ast}${\tiny$\pm$0.08} & 41.91$^{\ast}${\tiny$\pm$0.14} & \textbf{41.42}$^{\ast}${\tiny$\pm$0.25} & 81.52$^{\ast}${\tiny$\pm$0.33} & \textbf{24.77}$^{\ast}${\tiny$\pm$2.24} & \textbf{0.34}$^{\ast}${\tiny$\pm$0.00} & 0.89$^{\ast}${\tiny$\pm$0.00} & --\\
 & NSA-H & \textbf{91.27}$^{\ast}${\tiny$\pm$0.08} & 90.37{\tiny$\pm$0.10} & \textbf{91.25}$^{\ast}${\tiny$\pm$0.10} & \textbf{41.92}$^{\ast}${\tiny$\pm$0.19} & 41.36$^{\ast}${\tiny$\pm$0.31} & \textbf{81.70}$^{\ast}${\tiny$\pm$0.44} & 24.05$^{\ast}${\tiny$\pm$2.07} & \textbf{0.34}$^{\ast}${\tiny$\pm$0.01} & 0.89$^{\ast}${\tiny$\pm$0.00} & --\\
\midrule
CrossViT-S & Baseline & \textbf{91.09}{\tiny$\pm$0.06} & 87.96{\tiny$\pm$0.07} & 85.49{\tiny$\pm$0.68} & \textbf{15.71}{\tiny$\pm$1.16} & \textbf{15.69}{\tiny$\pm$1.12} & 32.12{\tiny$\pm$3.57} & 16.40{\tiny$\pm$0.64} & 0.61{\tiny$\pm$0.02} & \textbf{0.83}{\tiny$\pm$0.00} & 25.10{\tiny$\pm$0.98}\\
 & NSA & 90.62$^{\ast}${\tiny$\pm$0.04} & \textbf{89.47}$^{\ast}${\tiny$\pm$0.05} & \textbf{88.91}$^{\ast}${\tiny$\pm$0.31} & 13.39$^{\ast}${\tiny$\pm$0.81} & 13.08{\tiny$\pm$1.08} & \textbf{34.73}{\tiny$\pm$1.57} & 14.75{\tiny$\pm$1.59} & 0.56{\tiny$\pm$0.02} & 0.75$^{\ast}${\tiny$\pm$0.00} & \textbf{32.30}$^{\ast}${\tiny$\pm$1.70}\\
 & NSA-H & 90.75$^{\ast}${\tiny$\pm$0.07} & 89.34$^{\ast}${\tiny$\pm$0.05} & 88.83$^{\ast}${\tiny$\pm$0.12} & 13.72{\tiny$\pm$0.68} & 13.83{\tiny$\pm$0.99} & 34.59{\tiny$\pm$2.33} & \textbf{16.56}{\tiny$\pm$1.21} & \textbf{0.55}{\tiny$\pm$0.01} & 0.76$^{\ast}${\tiny$\pm$0.01} & 32.08$^{\ast}${\tiny$\pm$1.52}\\
\bottomrule
\end{tabular}
\end{table*}

\emph{Classification and robustness.} With global attention, the results on DeiT-S reproduce those of the models trained from scratch, without any cost in full-attention accuracy (Table~\ref{tab:v5cls}). NSA and NSA-H improve the mAP of the baseline by $0.50$ and $0.62$ points ($p<0.05$), and they improve it by $4.71$ and $4.55$ points with $40\%$ of the relations removed and by $8.82$ and $8.95$ points with top-$8$ attention. The baseline keeps $87.9\%$ of its mAP with top-$8$ attention, and NSA $97.1\%$. As on CIFAR and Tiny-ImageNet, our objectives also reduce the variance across seeds: the standard deviation of the top-$8$ mAP falls from $1.03$ to $0.21$ points, and that of the Grad-CAM mIoU from $2.07$ to $0.20$. On CrossViT-S, NSA improves the robustness to relation removal and to top-$8$ attention by $1.51$ and $3.42$ points, at the price of a lower mAP with full attention ($-0.46$ points; $-0.34$ for NSA-H). On Swin-T, the gains in robustness are small, $0.44$ points at $\rho=0.2$ and $0.94$ points with top-$8$ attention, because the baseline is already robust: it loses only $0.94$ and $0.67$ points under these perturbations, against $5.20$ and $10.90$ points for DeiT-S. Swin-T restricts each query to $49$ local relations, which already limits the dispersion of the information that our objective corrects in global attention; this is consistent with our first-order analysis (Proposition~\ref{prop:softmax}), which ties the instability of a query to the spread of its attention over many relations.

\begin{figure}[!t]
\centering
\includegraphics[width=\columnwidth]{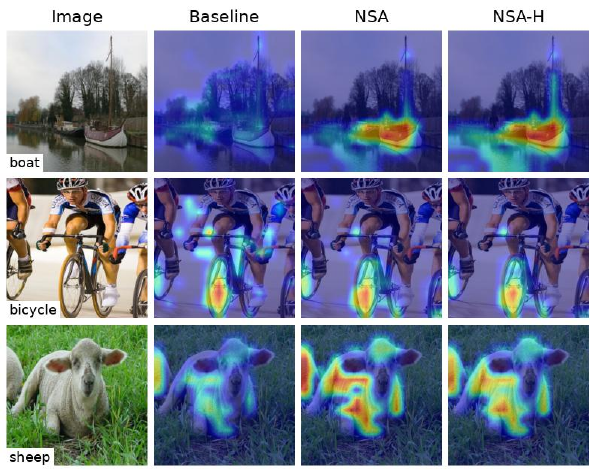}
\caption{Score-CAM of DeiT-S fine-tuned on Pascal VOC (first class of each image), from a second run with the settings and seed of Table~\ref{tab:v5cls}: images 3, 5 and 6 of Fig.~\ref{fig:v5deit} in the appendix. On the boat and the sheep, the maps of NSA and NSA-H concentrate on the object, whereas the baseline spreads over the background; on the bicycle the three models are similar. On the other three images (not shown), the maps of all models are diffuse (aeroplane, train), or those of our models are weaker than that of the baseline (locomotive).}
\label{fig:v5sc}
\end{figure}

\emph{Quality of the explanations.} The maps of the models trained with our objectives localize objects better on DeiT-S and Swin-T. On DeiT-S, NSA improves the mIoU of Grad-CAM by $6.15$ points and that of Score-CAM by $4.80$ points; with top-$16$ attention, the Grad-CAM mIoU of the baseline falls by $3.05$ points, whereas that of NSA rises by $0.67$, and NSA is $9.88$ points ahead. On Swin-T, where the robustness gains were small, the gains in explanation are the largest: $6.88$ points of Grad-CAM mIoU, $4.90$ points of Score-CAM mIoU, and $14.22$ points of pointing game ($81.52\%$ against $67.30\%$). The deletion score improves on both backbones ($0.30\to0.23$ and $0.47\to0.34$), which indicates that the regions highlighted by the maps are those on which the prediction depends. On CrossViT-S, Grad-CAM on the small-patch branch localizes objects poorly for all methods (about $15\%$ mIoU) and NSA lowers it by $2.32$ points; on the large-patch branch, which plays the role of parents, Grad-CAM is better for all methods and NSA improves it by $7.20$ points ($32.30\%$ against $25.10\%$). NSA-H recovers the Score-CAM mIoU of the baseline on the small-patch branch ($16.56\%$ against $14.75\%$ for NSA). Fig.~\ref{fig:v5sc} shows Score-CAM maps on three validation images; Grad-CAM maps of the first six images, without selection, are given in the appendix (Figs.~\ref{fig:v5deit} and~\ref{fig:v5swin}).

\emph{Segmentation and other measures.} With a UPerNet head, our objectives do not lower the segmentation mIoU of DeiT-S and make it more robust on Pascal VOC: with $40\%$ of the relations removed, NSA-H is $4.15$ points more accurate than the baseline, and with top-$8$ attention $3.54$ points; on Oxford-IIIT Pet~\cite{parkhi2012cats}, where the baseline is already robust, the gains are smaller, and on Swin-T all differences are at most $0.5$ point (two seeds; Table~\ref{tab:v5seg} and Fig.~\ref{fig:v5seg} in the appendix). Two measures do not improve: attention rollout, which uses attention weights without gradients and is $6.19$ points worse on NSA, and the insertion score, lower by $0.03$ to $0.07$ (Section~\ref{sec:supp-pre}).

\emph{Cost.} On pretrained backbones, a training step with NSA costs $1.6$ to $1.7$ times that of the baseline, and with NSA-H $1.7$ to $2.2$ times. Unlike Section~\ref{sec:exp-acc}, we did not train a compute-matched baseline in this setting.

\subsection{ImageNet-1K}\label{sec:exp-imagenet}
We finally fine-tune DeiT-S~\cite{touvron2021deit} (pretrained weights of \texttt{timm}, $79.80\%$ top-1) on ImageNet-1K~\cite{deng2009imagenet} for $30$ epochs with the four objectives of Section~\ref{sec:exp-pretrained}: no fine-tuning, standard fine-tuning (Baseline), NSA, and NSA-H. All runs share the same recipe: AdamW with learning rate $10^{-4}$ for a batch of $1{,}024$ images, two warm-up epochs and cosine decay to $10^{-6}$, weight decay $0.05$, stochastic depth $0.1$, Mixup ($0.8$), CutMix ($1.0$), and label smoothing ($0.1$); NSA and NSA-H use $\rho=0.8$ and $\lambda=1$, and the parents of NSA-H are blocks of $2\times2$ patches ($49$ parents of $4$ children). We evaluate on the $50{,}000$ validation images; head importance is computed on $5{,}000$ training images. We report one seed, on $8$ A100 GPUs. We also fine-tune with the two-pass objectives, R-Drop + DropKey and R-Drop + NSA-H, with the same recipe.

\begin{table*}[!t]
\caption{DeiT-S Fine-Tuned on ImageNet-1K for $30$ Epochs (One Seed): Top-1 Accuracy (\%) With Full Attention, With Relations Removed at Random ($\rho$), and With Top-$k$ Attention; Mean Attention Entropy (Nats); Top-1 Accuracy After Pruning $40\%$ of the Heads Ranked by Noisy Influence, Gradient Importance~\cite{michel2019sixteen}, Confidence~\cite{voita2019analyzing}, or at Random; Training Time (Minutes, $8$ A100). Best in Bold.}
\label{tab:imagenet}
\centering
\footnotesize
\setlength{\tabcolsep}{3pt}
\begin{tabular}{@{}l c ccc ccccc c cccc c@{}}
\toprule
& & \multicolumn{3}{c}{Random removal} & \multicolumn{5}{c}{Top-$k$ attention} & & \multicolumn{4}{c}{Pruning $40\%$ of the heads} & \\
\cmidrule(lr){3-5}\cmidrule(lr){6-10}\cmidrule(lr){12-15}
Method & Clean & $\rho{=}0.6$ & $0.4$ & $0.2$ & $4$ & $8$ & $16$ & $32$ & $64$ & Entropy & Infl. & Grad. & Conf. & Rand. & Time\\
\midrule
Pretrained (no fine-tuning) & 79.80 & 78.65 & 76.83 & 72.63 & 45.00 & 64.16 & 72.79 & 76.89 & 78.99 & 3.66 & 52.87 & 64.50 & 8.90 & 46.22 & --\\
Baseline & 79.85 & 78.75 & 77.01 & 73.13 & 45.86 & 64.46 & 72.93 & 77.19 & 79.06 & 3.65 & \textbf{53.50} & 62.38 & 11.90 & 45.75 & 80\\
NSA & 79.92 & 79.29 & 78.68 & 77.96 & 57.28 & 68.60 & 74.29 & \textbf{77.60} & 79.14 & 3.75 & 42.79 & 64.42 & 13.82 & 48.44 & 88\\
NSA-H & \textbf{79.94} & 79.26 & 78.52 & 77.56 & \textbf{57.33} & \textbf{69.14} & \textbf{74.43} & 77.56 & \textbf{79.15} & 3.75 & 41.83 & 65.10 & \textbf{14.13} & \textbf{48.77} & 112\\
R-Drop + DropKey & 79.81 & \textbf{79.57} & \textbf{79.06} & \textbf{78.15} & 49.95 & 65.51 & 73.42 & 77.49 & 79.29 & 3.80 & 44.11 & \textbf{65.49} & 9.18 & 46.95 & 88\\
R-Drop + NSA-H & 79.87 & 79.48 & 78.96 & 77.84 & 48.32 & 64.91 & 73.06 & 77.42 & 79.32 & 3.81 & 44.40 & 64.63 & 9.21 & 46.92 & 110\\
\bottomrule
\end{tabular}
\end{table*}

The results confirm, at the scale of ImageNet-1K and with $196$ tokens, the main effect observed on the smaller datasets (Table~\ref{tab:imagenet}). Our objectives keep the full-attention accuracy: NSA and NSA-H reach $79.92\%$ and $79.94\%$, against $79.85\%$ for standard fine-tuning of the same length. With the four strongest relations per query, they are $11.42$ and $11.47$ points more accurate than the baseline ($57.28\%$ and $57.33\%$ against $45.86\%$), a gain of the same size as on CIFAR-100 and Tiny-ImageNet; with $k=8$ and $k=16$, NSA-H is ahead by $4.68$ and $1.50$ points. Under random removal of $40\%$ of the relations ($\rho=0.2$), NSA loses $1.96$ points and NSA-H $2.38$ points, against $6.72$ points for the baseline. Standard fine-tuning, in contrast, barely changes the robustness of the pretrained model. As on the smaller datasets, the gain is not due to a more concentrated attention: the mean entropy of NSA and NSA-H is slightly \emph{higher} than that of the baseline ($3.75$ against $3.65$ nats). The guidance by parents gives NSA-H a small advantage over NSA with top-$8$ attention ($+0.54$ points) and in pruning by gradient importance ($+0.68$ points), at a training time $27\%$ higher.

NSA and NSA-H are also more prunable: after removing $40\%$ of the heads, they are $2.0$ to $3.0$ points more accurate than the baseline when the heads are ranked by gradient importance or at random. Noisy influence, however, does not carry over to this setting: on all models it is a worse criterion than gradient importance, and on our models it is even worse than random ranking ($42.79\%$ and $41.83\%$ against $48.44\%$ and $48.77\%$). This contradicts the trend observed on the smaller models trained from scratch (Section~\ref{sec:exp-pruning} in the appendix). A plausible explanation is that, after fine-tuning for stability under the same noise, the output of a pretrained model varies too little when a single head is noised to rank the heads reliably on $5{,}000$ images. Noisy influence remains an analysis tool, and gradient importance the criterion we recommend.

The two-pass objectives behave differently after pretraining. They also keep the full-attention accuracy ($79.81\%$ and $79.87\%$) and are the most robust to random removal: R-Drop + DropKey loses only $1.66$ points at $\rho=0.2$, and it is the most accurate model after pruning $40\%$ of the heads by gradient importance ($65.49\%$). With top-4 attention, however, they are $7.33$ and $8.96$ points less accurate than NSA, while remaining $4.09$ and $2.46$ points above the baseline. This reverses the order observed when training from scratch (Section~\ref{sec:exp-twopass}), and Proposition~\ref{prop:biasvar} suggests why. The two objectives share the variance term and differ by the bias term, which pulls the masked predictions toward the full-attention one. When training from scratch, the full-attention prediction is itself being learned and may rely on information spread over many relations, so tying the masked passes to it limits sparse attention. After pretraining, the full-attention prediction of DeiT-S is accurate from the first step, and the bias term transfers it to the masked passes, which is what top-$k$ attention needs. The clean anchor is then a cost when it is weak and an asset when it is strong. In practice, we recommend the two-pass form when training from scratch and the anchored form when fine-tuning a pretrained model. Guidance by parents does not improve the two-pass objective in this setting: R-Drop + NSA-H is $1.63$ and $0.60$ points below R-Drop + DropKey with top-4 and top-8 attention (one seed), whereas in the anchored form NSA-H matches or exceeds NSA.

\subsection{Limitations}\label{sec:limitations}
Two limitations matter most. First, our objectives double the cost of a training step, and at equal compute a longer standard training is more accurate with full attention than NSA on CIFAR-10 and CIFAR-100, by about one point; the benefit of our objectives lies in sparse attention, robustness to relation removal, prunability, and stability across seeds. Second, the gain of guidance by parents is modest, about one point with sparse attention, absent on CIFAR-10, and established with few seeds; on DeiT-S fine-tuned on ImageNet-1K, evaluated with one seed, it brings no gain in the two-pass form, and our explanation of the reversal between the two forms by the quality of the anchor is tested only in that case.

\section{Conclusion}\label{sec:conclusion}
Viewing the prediction of a ViT as a Boolean function of its relation mask explains what consistency under random relation removal does. The anchored penalty is the sum of a variance and a bias term, and the two-pass penalty is twice the variance alone; accordingly, the two-pass form is the more accurate when training from scratch, and the anchored form when fine-tuning a pretrained model, whose anchor is accurate. A first-order analysis of the masked softmax, which matches measured instabilities within $5\%$, shows that stability does not by itself tell the model where to attend, whereas non-uniform removal does; it motivates NSA-H, in which coarse parent tokens guide the allocation of the noise, and bounds the share of the cost that the parents can steer, which explains the modest size of the guidance gain. Our objectives produce attention that remains accurate when it is made sparse, when relations are removed, or when heads are pruned, up to $12$ points of top-4 accuracy above a compute-matched baseline and more than $11$ points on ImageNet-1K, at the price of a lower full-attention accuracy on the two easier datasets trained from scratch. Natural extensions are parents learned from the content of the image, and the use of parents to skip the computation of their children's relations at inference.

\appendices
\section{Complements to the Background}\label{sec:supp-bg}
\subsection{Influences}
The influence of coordinate $i$ is $\Inf_i[f]=\E_x[(D_if)(x)^2]=\sum_{S\ni i}\hat f(S)^2$, where $D_if(x)=\frac12\big(f(x^{i\to1})-f(x^{i\to-1})\big)$. For $f:\cube^n\to\cube$ it equals the probability that flipping $x_i$ changes $f(x)$. The total influence is $I[f]=\sum_i\Inf_i[f]=\sum_S|S|\,\hat f(S)^2$, and the $\rho$-stable influence is $\Inf^{(\rho)}_i[f]=\sum_{S\ni i}\rho^{|S|-1}\hat f(S)^2$, which discounts the contribution of high-order interactions~\cite{odonnell2014analysis}.

\subsection{Structural Results}
We recall, informally, three results that guide our design; precise statements are in the cited references.
\begin{itemize}
\item \emph{Hypercontractivity}~\cite{bonami1970etude,beckner1975inequalities}: for $1\le p\le q$ and $0\le\rho\le\sqrt{(p-1)/(q-1)}$, $\|T_\rho f\|_q\le\|f\|_p$. Low-degree functions are therefore ``reasonable'': their higher moments are controlled by their variance.
\item \emph{Friedgut's junta theorem}~\cite{friedgut1998boolean}: a Boolean-valued $f$ with total influence $I[f]\le K$ is $\varepsilon$-close to a function that depends on only $2^{O(K/\varepsilon)}$ coordinates. Small total influence thus implies dependence on few variables.
\item \emph{Majority is Stablest}~\cite{mossel2010noise}: among balanced functions $f:\cube^n\to[-1,1]$ whose individual influences are all small, noise stability is asymptotically maximized by the majority function, with $\Stab_\rho\le1-\frac{2}{\pi}\arccos\rho+o(1)$. High stability is therefore achievable by functions that spread their dependence evenly over many variables.
\end{itemize}
The last two results point in different directions: small total influence forces concentration, whereas high stability is compatible with spreading. Section~\ref{sec:method} makes this tension explicit for the masked softmax.

\subsection{Gaussian Counterpart}
On $\R^n$ with the standard Gaussian measure, the analogue of $T_\rho$ is the Ornstein--Uhlenbeck operator $U_\rho f(x)=\E_{z}\big[f(\rho x+\sqrt{1-\rho^2}\,z)\big]$ (Mehler's formula), whose eigenfunctions are the Hermite polynomials, with $U_\rho H_k=\rho^kH_k$, and which is hypercontractive~\cite{nelson1973free,gross1975logarithmic}. It is the operator used in randomized smoothing~\cite{cohen2019certified} and in the forward process of diffusion models~\cite{ho2020denoising}. We use the Boolean version, since attention relations are naturally present or absent.

\section{Noisy Influence of Attention Heads}\label{sec:supp-headinf}
For head $(\ell,h)$, let $E_{\ell h}$ be its set of relations and let $N^{(\ell h)}_\rho(\one)$ denote the distribution that applies $N_\rho$ to the coordinates in $E_{\ell h}$ and keeps all other relations. We define the noisy influence of the head as
\begin{equation}\label{eq:headinf}
I_{\ell h}(\rho)=\E_{x}\,\E_{m'\sim N^{(\ell h)}_\rho(\one)}\big\|F_x(\one)-F_x(m')\big\|^2 .
\end{equation}

\begin{proposition}[First-order noisy influence]\label{prop:headinf}
Let $\one^{\oplus e}$ denote the anchor with relation $e$ removed. As $q=\frac{1-\rho}{2}\to0$,
\begin{equation}\label{eq:headinf1}
I_{\ell h}(\rho)=q\sum_{e\in E_{\ell h}}\E_x\big\|F_x(\one)-F_x(\one^{\oplus e})\big\|^2+O(q^2).
\end{equation}
\end{proposition}
\begin{IEEEproof}
Exactly one relation of $E_{\ell h}$ is removed with probability $q+O(q^2)$ for each $e$, two or more with probability $O(q^2)$, and $\|F_x(\one)-F_x(m')\|^2\le2$ since both are probability vectors.
\end{IEEEproof}

The leading term is the sensitivity of the prediction to individual relations of the head at the anchor, a local analogue of the total influence restricted to $E_{\ell h}$. For moderate $\rho$, $I_{\ell h}(\rho)$ also accounts for interactions between relations removed together, with a weight that decreases with their number, in the spirit of the $\rho$-stable influence. We estimate~\eqref{eq:headinf} by Monte Carlo on held-out images and prune heads in increasing order of $I_{\ell h}$ (Algorithm~\ref{alg:influence}). Unlike gradient-based importance~\cite{michel2019sixteen}, which linearizes the loss with respect to a head gate, $I_{\ell h}$ measures the effect of finite perturbations of the head's relations; unlike confidence~\cite{voita2019analyzing}, it does not rely on the magnitude of attention weights.

\begin{algorithm}[!t]
\caption{Noisy Head Influence and Head Pruning}\label{alg:influence}
\begin{algorithmic}[1]
\REQUIRE trained model; held-out images $\{x_n\}_{n=1}^{M}$; $\rho$; number of samples $S$; pruning fraction $f$
\FOR{each image batch}
\STATE $P_n\gets F_{x_n}(\one)$
\FOR{each head $(\ell,h)$ and $s=1,\ldots,S$}
\STATE draw $m'\sim N^{(\ell h)}_\rho(\one)$ (noise on the relations of head $(\ell,h)$ only)
\STATE $\hat I_{\ell h}\mathrel{+}=\frac{1}{MS}\sum_n\|P_n-F_{x_n}(m')\|^2$
\ENDFOR
\ENDFOR
\STATE sort heads by increasing $\hat I_{\ell h}$ and set the output gate $\xi_{\ell h}=0$ of the first $\lfloor fLH\rfloor$ heads
\RETURN pruned model
\end{algorithmic}
\end{algorithm}

\subsection{Diagnostics of Attention Allocation}\label{sec:diagnostics}
Besides accuracy, we use the following diagnostics, computed on held-out images.
\emph{Robustness to relation removal}: the accuracy of the model evaluated with $m'\sim N_\rho(\one)$ instead of the anchor, averaged over three mask draws, for $\rho\in\{0.9,0.8,0.6,0.4,0.2\}$; at $\rho=0.2$, $40\%$ of the relations are removed.
\emph{Top-$k$ attention}: the accuracy when each query keeps only its $k$ largest scores before the softmax; the ratio of top-$k$ to full-attention accuracy measures how much of the useful information is carried by the strongest relations.
\emph{Attention entropy}: the Shannon entropy of the attention rows at the anchor, averaged over layers, heads, and queries.
\emph{Head importance}: the noisy influence~\eqref{eq:headinf}, the gradient-based importance $|\partial\mathcal L/\partial\xi_{\ell h}|$ of a head gate $\xi_{\ell h}$ evaluated at $\xi=1$~\cite{michel2019sixteen}, the confidence, i.e., the mean maximum attention weight of the head~\cite{voita2019analyzing}, and a random order; for each criterion, we prune an increasing fraction of the lowest-ranked heads and report the accuracy.

\section{Additional Results on Models Trained From Scratch}\label{sec:supp-scratch}
\subsection{Longer Training and Stability Across Seeds}\label{sec:exp-duration}
\begin{figure*}[!t]
\centering
\includegraphics[width=\textwidth]{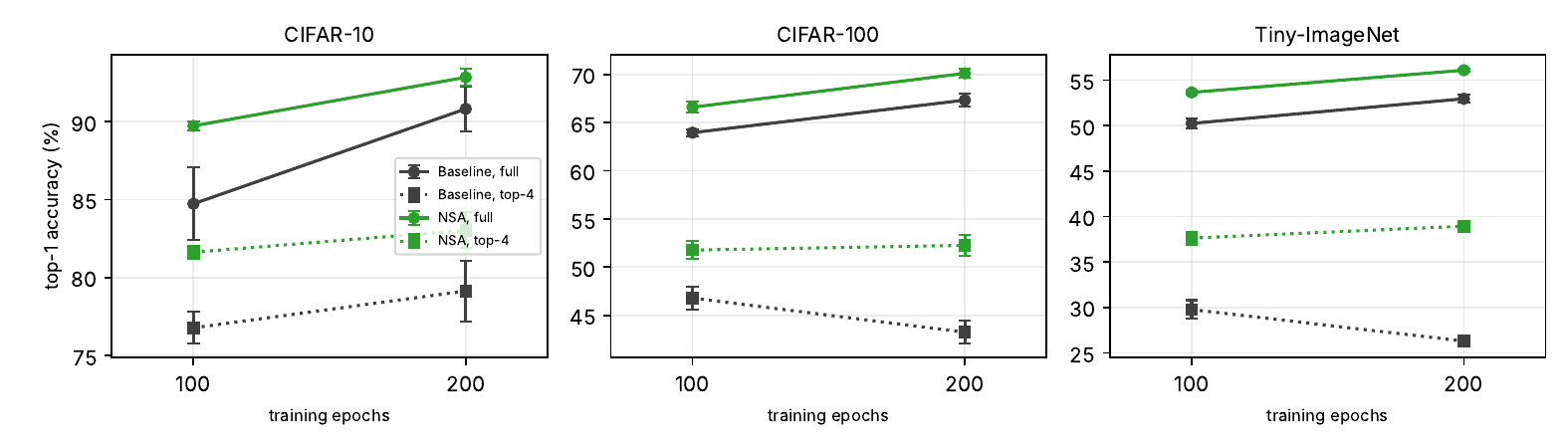}
\caption{Effect of the training length on full-attention (solid) and top-4 (dotted) accuracy, mean $\pm$ standard deviation over three seeds. Training the baseline twice as long improves its full-attention accuracy but lowers its top-4 accuracy on CIFAR-100 and Tiny-ImageNet; training NSA twice as long improves both.}
\label{fig:duration}
\end{figure*}

\begin{figure}[!t]
\centering
\includegraphics[width=\columnwidth]{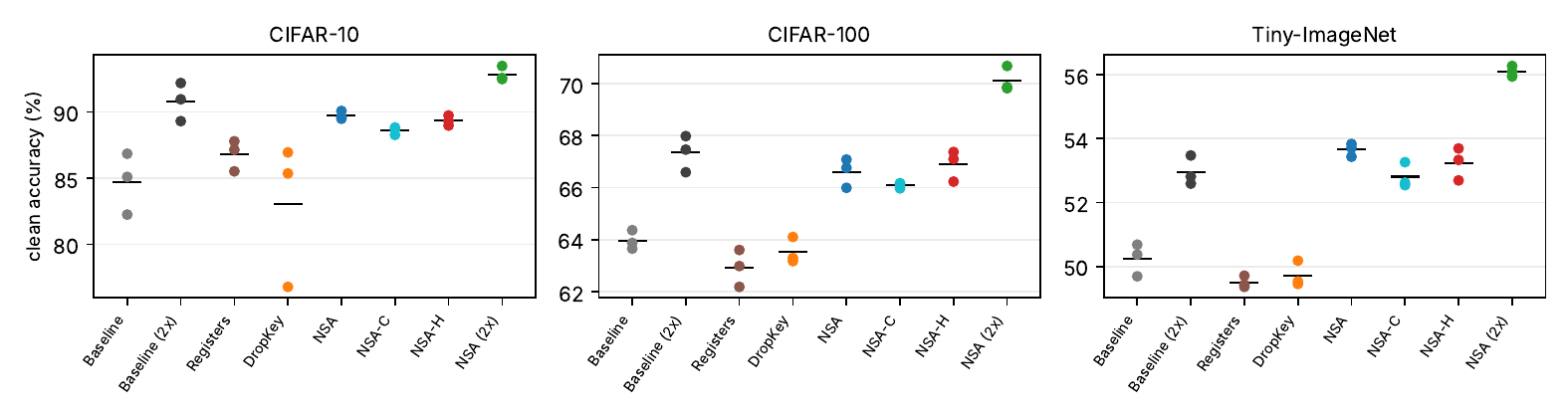}
\caption{Clean accuracy of each seed (dots) and mean (bar). Our objectives vary less across seeds than the baselines; DropKey collapses for one seed on CIFAR-10.}
\label{fig:seeds}
\end{figure}

Fig.~\ref{fig:duration} shows the effect of the training length discussed in Section~\ref{sec:exp-durmain}, and Fig.~\ref{fig:seeds} the clean accuracy of each seed discussed in Section~\ref{sec:exp-seeds}.

\begin{table*}[!t]
\caption{Ablation of the Parents' Judge (Seed $0$): Top-1 Accuracy (\%) and Training Time (Minutes) of NSA-H When the Parents Judge Their Relations by Their Attention Weights or by the Sensitivity of the Loss.}
\label{tab:judge}
\centering
\footnotesize
\setlength{\tabcolsep}{2.4pt}
\begin{tabular}{@{}l ccccc c ccccc c ccccc@{}}
\toprule
& \multicolumn{5}{c}{CIFAR-10} && \multicolumn{5}{c}{CIFAR-100} && \multicolumn{5}{c}{Tiny-ImageNet}\\
\cmidrule{2-6}\cmidrule{8-12}\cmidrule{14-18}
Judge & Clean & $\rho{=}0.2$ & Top-4 & Top-8 & Min. && Clean & $\rho{=}0.2$ & Top-4 & Top-8 & Min. && Clean & $\rho{=}0.2$ & Top-4 & Top-8 & Min.\\
\midrule
Attention weights (NSA-H) & 89.74 & 88.07 & 81.76 & 86.22 & 62 &  & 67.10 & 64.61 & 53.93 & 61.88 & 62 &  & 53.33 & 50.94 & 38.66 & 46.68 & 125\\
Sensitivity $|\partial\CE/\partial s|$ & 89.48 & 87.62 & 80.28 & 85.26 & 83 &  & 67.02 & 64.46 & 53.17 & 60.65 & 83 &  & 52.75 & 50.57 & 37.26 & 45.34 & 167\\
\bottomrule
\end{tabular}
\end{table*}
\subsection{Ablation: What Should the Parents Judge?}\label{sec:exp-judge}
In NSA-H, the parents judge their relations by attention weights. A judge closer to the noise operator replaces the parent attention by the sensitivity of the loss to the children's attention scores, $|\partial\CE/\partial s_{ij}|$, computed on the clean pass and pooled over each pair of parents, which by Proposition~\ref{prop:headinf} is the first-order effect of removing a relation. Table~\ref{tab:judge} compares the two judges for seed $0$. The sensitivity judge is not better: its clean accuracy is $0.08$ to $0.58$ points lower, its top-4 accuracy $0.76$ to $1.48$ points lower, and it costs about $34\%$ more training time because of the additional backward pass. Its only advantage is a higher accuracy after pruning heads by noisy influence on CIFAR-10 ($+1.55$ points), which is consistent with its criterion, a sensitivity, being the same as that of the noisy influence. We interpret this as follows: top-$k$ attention keeps the relations with the largest \emph{scores}, so a judge based on attention scores trains the model to work with the relations that top-$k$ will keep. The criterion of the judge should match the use that will be made of the attention, and we keep the attention-based judge in NSA-H. This conclusion rests on one seed.

\subsection{Concentration (NSA-C)}\label{sec:exp-alloc}
With the corrections of Section~\ref{sec:method}, the entropy penalty concentrates attention without collapse: the mean entropy falls from $3.42$, $3.64$, and $3.72$ nats for NSA to $1.96$, $2.27$, and $2.56$ nats ($p<0.01$ on every dataset), while the clean accuracy decreases by $1.13$, $0.52$, and $0.85$ points and remains above that of the baseline by $3.86$, $2.13$, and $2.56$ points. Among the methods of equal cost, NSA-C has the highest top-4 accuracy on CIFAR-10 ($82.15\%$) and the highest accuracy after pruning $40\%$ of the heads by gradient importance on the three datasets (Table~\ref{tab:pruning}). This contrasts with the collapse of an uncorrected entropy penalty (Section~\ref{sec:exp-prelim}) and confirms Remark~\ref{rem:degenerate}: once the reward for attending to oneself is removed, an entropy penalty concentrates attention instead of suppressing it. The same holds for the attention of the class token in the last layer: on the first eight Tiny-ImageNet validation images, the share of this attention carried by the eight strongest patches (out of $64$), averaged over three seeds, is $0.40$ for NSA-C against $0.31$ for NSA, NSA-H, and the compute-matched baseline. NSA and NSA-H therefore do not concentrate the attention of the class token, which agrees with the entropy measurements and with Proposition~\ref{prop:hetero}.

\begin{figure*}[!t]
\centering
\includegraphics[width=\textwidth]{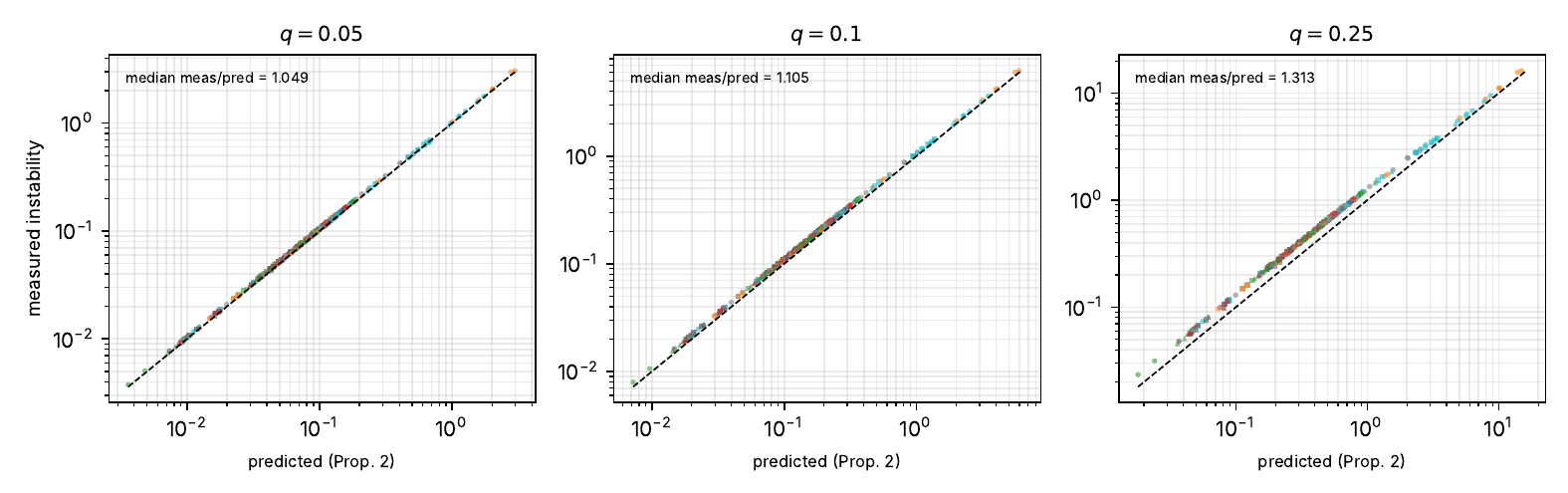}
\caption{Validation of Proposition~\ref{prop:softmax}: measured instability of the attention output under random removal of the non-self relations with probability $q$, against the first-order prediction, per layer, for all methods and datasets (seeds $1$ and $2$, double precision; circles: CIFAR-10, squares: CIFAR-100, triangles: Tiny-ImageNet). Dashed: identity.}
\label{fig:prop2}
\end{figure*}
\subsection{Validation of the First-Order Analysis}\label{sec:exp-prop2}
For every layer, we compare the instability predicted by Proposition~\ref{prop:softmax}, $q\sum_{j}(a_j/(1-a_j))^2\|v_j-\bar o\|^2$ averaged over queries, heads, and images, with its Monte Carlo estimate under random removal of the non-self relations with probability $q$ (eight samples), computed in double precision (Fig.~\ref{fig:prop2}). Over the $336$ layers of all methods, datasets, and seeds $1$ and $2$, the median ratio of measured to predicted instability is $1.049$ at $q=0.05$, $1.105$ at $q=0.1$, and $1.313$ at $q=0.25$, and the mean ratio of every model at $q=0.05$ lies between $1.033$ and $1.054$, NSA-C included. The prediction thus holds within $5\%$ in the regime of the proposition, and remains accurate up to a factor close to $1/(1-q)$, the correction expected when removing several relations at once, well beyond it.

\begin{table*}[!t]
\caption{Head Pruning: Top-1 Accuracy (\%) After Removing the $40\%$ Lowest-Ranked Heads According to Noisy Influence (Infl.), Gradient Importance (Grad.)~\cite{michel2019sixteen}, Confidence (Conf.)~\cite{voita2019analyzing}, and a Random Order (Rand.), Mean Over Three Seeds. Best Criterion per Model and Dataset in Bold.}
\label{tab:pruning}
\centering
\footnotesize
\setlength{\tabcolsep}{3.2pt}
\begin{tabular}{@{}l cccc c cccc c cccc@{}}
\toprule
& \multicolumn{4}{c}{CIFAR-10} && \multicolumn{4}{c}{CIFAR-100} && \multicolumn{4}{c}{Tiny-ImageNet}\\
\cmidrule{2-5}\cmidrule{7-10}\cmidrule{12-15}
Model & Infl. & Grad. & Conf. & Rand. && Infl. & Grad. & Conf. & Rand. && Infl. & Grad. & Conf. & Rand.\\
\midrule
Baseline & \textbf{78.98} & 78.87 & 61.57 & 73.22 &  & 56.85 & \textbf{57.38} & 52.08 & 47.22 &  & 36.73 & \textbf{42.77} & 37.38 & 36.31\\
Baseline ($2\times$) & 81.77 & \textbf{83.77} & 80.32 & 78.32 &  & 55.15 & \textbf{61.12} & 56.38 & 49.94 &  & 39.07 & \textbf{45.35} & 43.15 & 37.91\\
Registers~\cite{darcet2024registers} & 80.35 & \textbf{80.65} & 69.53 & 76.46 &  & \textbf{56.65} & 56.45 & 45.65 & 45.14 &  & 36.42 & \textbf{42.50} & 36.32 & 33.14\\
DropKey~\cite{li2023dropkey} & 76.12 & \textbf{77.28} & 60.02 & 70.73 &  & 56.17 & \textbf{56.60} & 48.82 & 47.19 &  & 35.85 & \textbf{41.83} & 37.43 & 35.84\\
\midrule
NSA (ours) & 83.33 & \textbf{84.68} & 81.52 & 81.98 &  & 61.35 & \textbf{61.57} & 57.65 & 53.34 &  & 43.78 & \textbf{45.98} & 45.43 & 39.10\\
NSA-C (ours) & 84.30 & \textbf{85.42} & 62.22 & 79.41 &  & \textbf{62.45} & 62.12 & 34.70 & 50.57 &  & 44.75 & \textbf{47.00} & 31.68 & 37.39\\
NSA-H (ours) & 82.12 & \textbf{84.48} & 80.32 & 81.21 &  & \textbf{61.18} & 60.75 & 57.18 & 52.37 &  & 43.08 & \textbf{46.35} & 45.62 & 39.17\\
NSA ($2\times$, ours) & \textbf{87.13} & 86.80 & 84.73 & 84.24 &  & 62.62 & \textbf{63.03} & 62.52 & 55.78 &  & 44.28 & \textbf{48.02} & 48.00 & 41.21\\
\bottomrule
\end{tabular}
\end{table*}

\begin{figure*}[!t]
\centering
\includegraphics[width=0.97\textwidth]{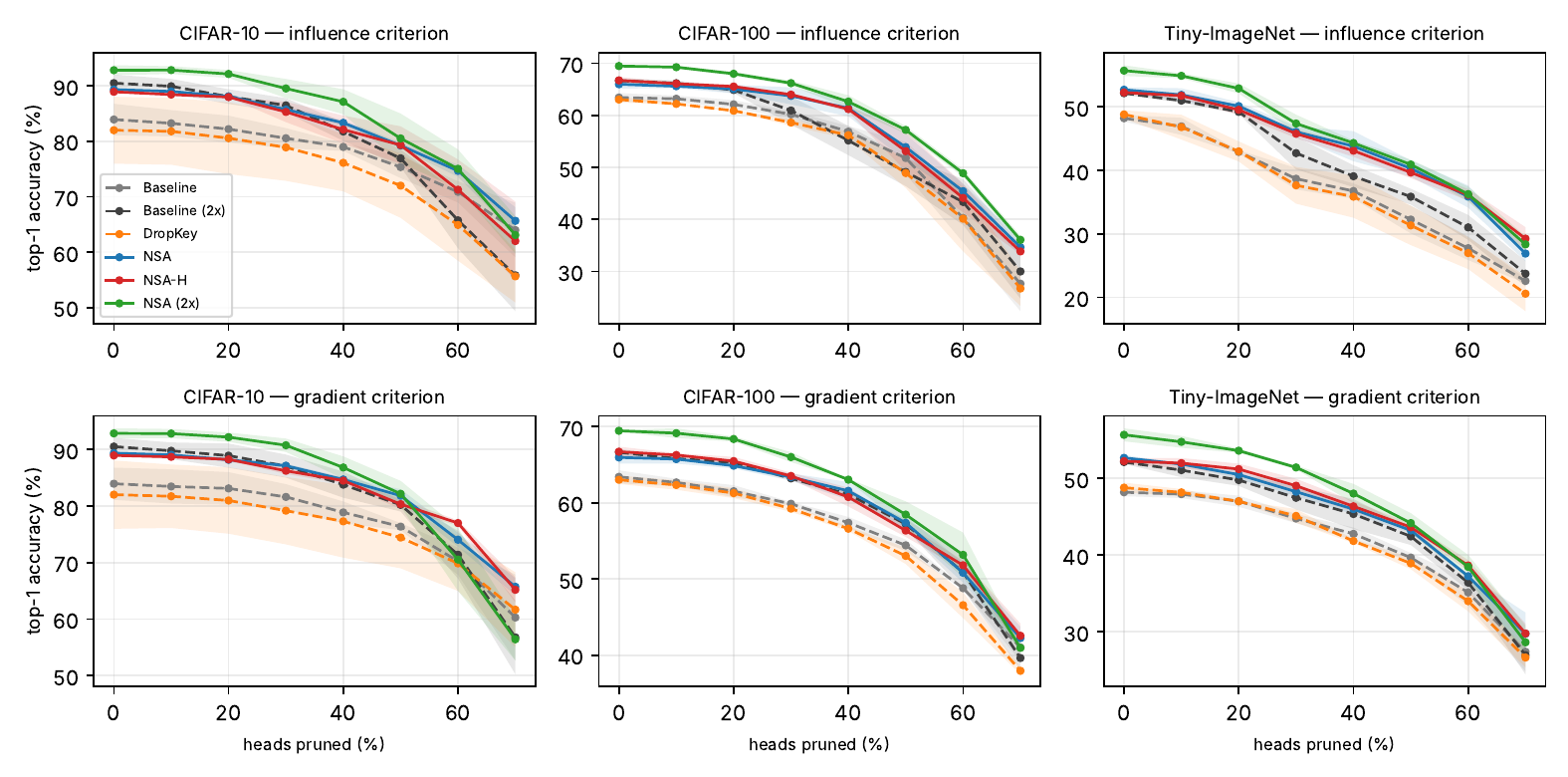}
\caption{Accuracy as a function of the fraction of pruned heads, for heads ranked by noisy influence (top) and by gradient importance (bottom), mean over three seeds.}
\label{fig:pruning}
\end{figure*}
\subsection{Head Pruning}\label{sec:exp-pruning}
Table~\ref{tab:pruning} and Fig.~\ref{fig:pruning} report the accuracy after pruning heads. The models trained with our objectives are the most prunable: after removing $40\%$ of the heads, NSA ($2\times$) is the most accurate model on the three datasets, and among models of equal cost, NSA-C is the most accurate on the three datasets with its best criterion. Under random pruning, NSA keeps $82.0\%$, $53.3\%$, and $39.1\%$, against $78.3\%$, $49.9\%$, and $37.9\%$ for the compute-matched baseline.

Noisy influence behaves differently on our models and on the baselines. On the compute-matched baseline, ranking heads by noisy influence is $2.0$, $6.0$, and $6.2$ points worse than ranking them by gradient importance. On NSA, the gap shrinks to $1.4$, $0.3$, and $2.2$ points, and on NSA ($2\times$) to $-0.3$, $0.4$, and $3.7$ points: on these small models trained from scratch, noisy influence becomes a reliable criterion once the model is trained to be stable under the same noise. This does not carry over to a pretrained DeiT-S fine-tuned on ImageNet-1K (Section~\ref{sec:exp-imagenet}). Pruning by noisy influence, NSA is $1.57$, $6.20$, and $4.72$ points more accurate than the compute-matched baseline ($p=0.021$ and $p=0.040$ on CIFAR-100 and Tiny-ImageNet), and NSA ($2\times$) $5.37$, $7.47$, and $5.22$ points ($p=0.035$ and $p=0.033$ on CIFAR-100 and Tiny-ImageNet). Gradient importance remains the better criterion overall, and we use noisy influence as an analysis tool, whose first-order meaning is given by Proposition~\ref{prop:headinf}, rather than as a pruning method.

\subsection{Preliminary Study With Weak Augmentation}\label{sec:exp-prelim}
In a preliminary study with the same model and schedule but only crops and flips (one seed), the models overfit, and the compute-matched baseline improved over the baseline on CIFAR-10 ($+0.83$ points) but not on CIFAR-100 ($-0.37$) and Tiny-ImageNet ($-0.89$). NSA was then the most accurate method on the three datasets, $1.50$, $1.73$, and $2.43$ points above the baseline and $0.64$, $1.22$, and $2.00$ points above the best other method, including the compute-matched baseline. An earlier version of NSA-C, with $\beta=0.05$ and the entropy of the full rows in all layers without warm-up, collapsed: its mean entropy fell to $0.36$ and $0.58$ nats on CIFAR-10 and CIFAR-100, and its accuracy fell $9.50$ and $5.48$ points below the baseline, as predicted by Remark~\ref{rem:degenerate}. The comparison with the compute-matched baseline therefore depends on the regime: NSA is ahead of it when longer training overfits, and behind it on the easier datasets when $100$ epochs undertrain the model.

\section{Additional Results on Pretrained Backbones}\label{sec:supp-pre}
\subsection{Protocol}
\emph{Setup.} We use the weights of the \texttt{timm} library~\cite{wightman2019timm}. For multi-label classification on Pascal VOC 2012~\cite{everingham2010pascal} ($5{,}717$ training and $1{,}449$ validation images, $20$ classes), each backbone is fine-tuned for $30$ epochs with AdamW, learning rates $5\times10^{-5}$ for the backbone and $5\times10^{-4}$ for the head, weight decay $0.05$, batch size $32$, and two warm-up epochs, with three seeds. For semantic segmentation, a UPerNet head~\cite{xiao2018unified} is trained on DeiT-S and Swin-T, for $30$ epochs on the trimaps of Oxford-IIIT Pet~\cite{parkhi2012cats} (pet, background, boundary) and $60$ epochs on the $1{,}464$ segmentation training images of Pascal VOC, with learning rates $6\times10^{-5}$ and $6\times10^{-4}$ and two seeds; we report the mIoU on the Pet test set and the $1{,}449$ VOC validation images. We do not use CrossViT-S for segmentation: its two branches, with token grids of different sizes, have no standard multi-scale adaptation to a UPerNet head. NSA and NSA-H use the settings of Section~\ref{sec:setup} ($\rho=0.8$, $\lambda=1$) in every self-attention layer: within each window for Swin-T, where the parents are the $2\times2$ blocks of a window, and in the self-attention of both branches for CrossViT-S, whose cross-attention is left unchanged. As in Section~\ref{sec:exp-sparse}, we evaluate each model with full attention, with relations removed at random ($\rho=0.6$ and $\rho=0.2$), and with top-$k$ attention; for Swin-T, top-$8$ keeps $8$ of the $49$ relations of each query in its window.

\emph{Explanation maps and their evaluation.} We compute Grad-CAM~\cite{selvaraju2017gradcam} on the tokens of the last block ($14\times14$ for DeiT-S, $7\times7$ for Swin-T, and, for CrossViT-S, $20\times20$ for the small-patch branch and $14\times14$ for the large-patch branch, which we call its parents), Score-CAM~\cite{wang2020scorecam} on the first $300$ validation images, and attention rollout~\cite{abnar2020quantifying} for DeiT-S. Grad-CAM is also computed with top-$k$ attention ($k=16$, and $k=8$ for Swin-T). We evaluate every map against the ground-truth masks of the VOC validation images: maps are normalized by their maximum, a background threshold is selected per model in $\{0.05,0.10,\dots,0.65\}$, and we report the mIoU of the resulting segmentation, the pointing game~\cite{zhang2018topdown} (whether the maximum of the map falls within $15$ pixels of the object), and the deletion and insertion scores~\cite{petsiuk2018rise} of the Grad-CAM map on $500$ images.

\subsection{Grad-CAM Maps}
\begin{figure*}[!t]
\centering
\includegraphics[width=0.95\textwidth]{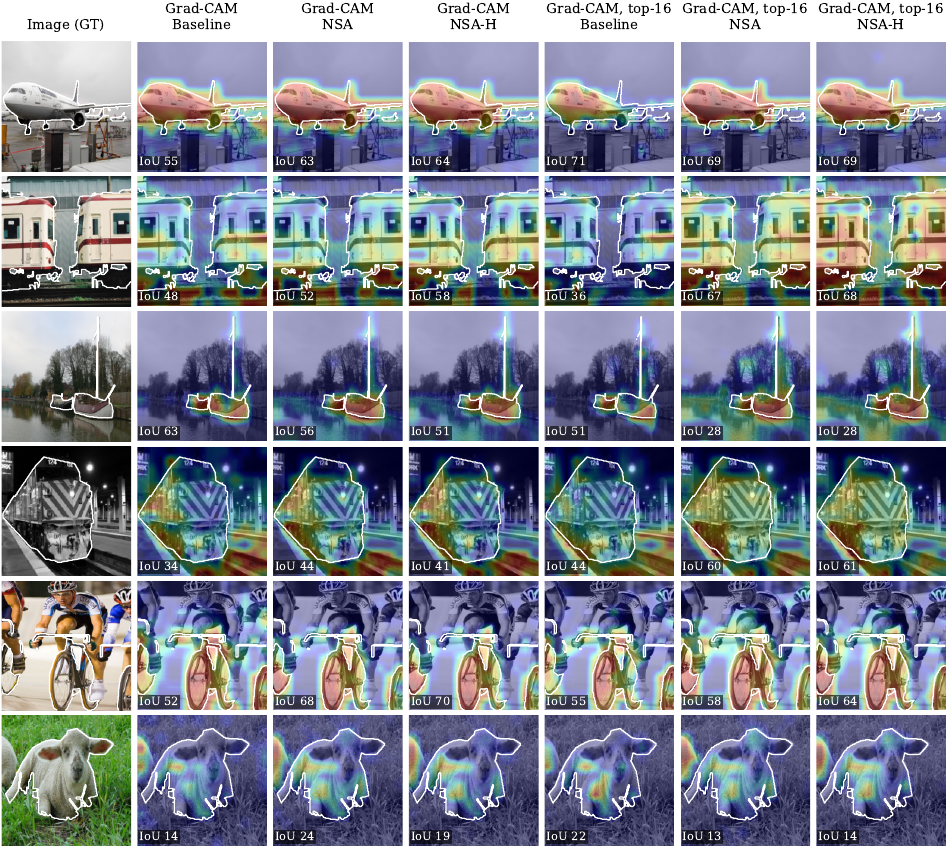}
\caption{Grad-CAM of DeiT-S fine-tuned on Pascal VOC (seed $0$) on the first six validation images, for the first class of each image, with full attention (columns 2--4) and with top-$16$ attention (columns 5--7). White: ground-truth mask of the class. Bottom left: IoU (\%) of the map thresholded at the background threshold selected for each model and type of map. The images are not selected; the IoU varies from image to image, and the means are in Table~\ref{tab:v5cls}.}
\label{fig:v5deit}
\end{figure*}

\begin{figure*}[!t]
\centering
\includegraphics[width=0.95\textwidth]{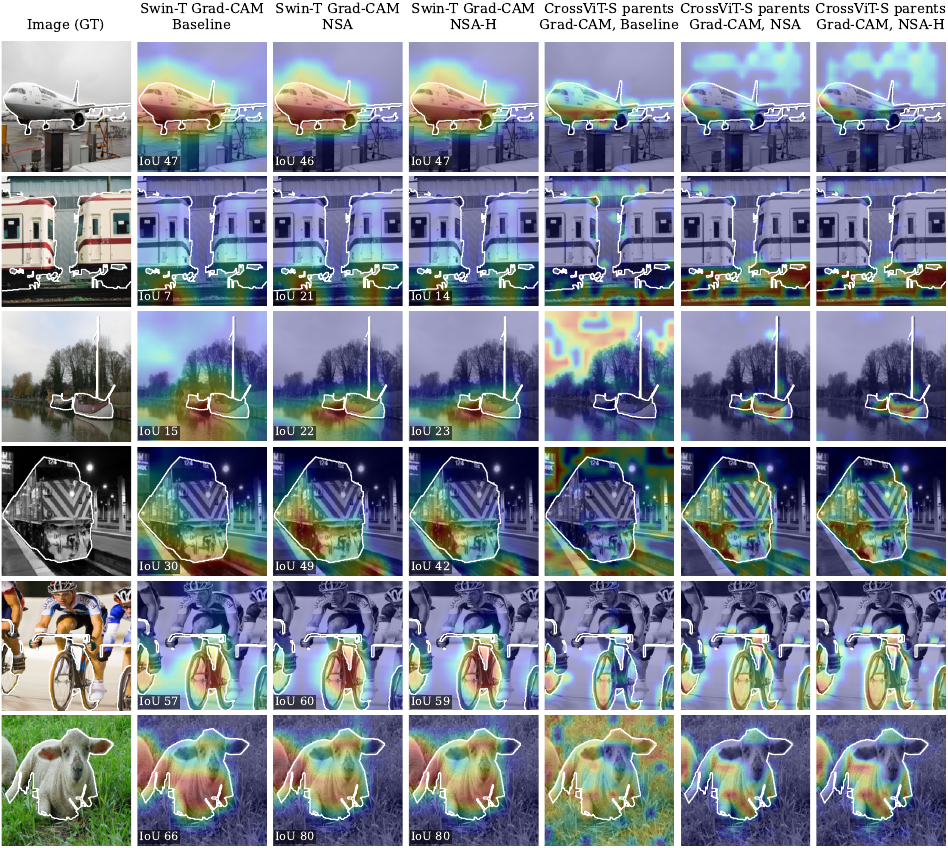}
\caption{Grad-CAM of Swin-T (columns 2--4) and of the large-patch branch (parents) of CrossViT-S (columns 5--7) on the same images as Fig.~\ref{fig:v5deit} (seed $0$). For Swin-T, bottom left: IoU (\%) of the thresholded map.}
\label{fig:v5swin}
\end{figure*}

Figs.~\ref{fig:v5deit} and~\ref{fig:v5swin} show the Grad-CAM maps of the first six Pascal VOC validation images, without selection; the corresponding means are in Table~\ref{tab:v5cls}.

\subsection{Attention Rollout and Insertion}
Two measures do not improve. Attention rollout is $6.19$ points worse on NSA than on the baseline ($5.33$ on NSA-H): rollout multiplies the attention matrices of all layers, whose entropy is slightly higher under NSA ($3.85$ against $3.74$ nats), and it uses the attention weights without the gradients. This agrees with our analysis: NSA does not concentrate attention overall but places the information in the strongest relations, which the gradient-based maps capture and rollout does not. The insertion score is also slightly lower, by $0.03$ to $0.07$, on the three backbones.

\subsection{Segmentation}
\begin{figure*}[!t]
\centering
\includegraphics[width=0.85\textwidth]{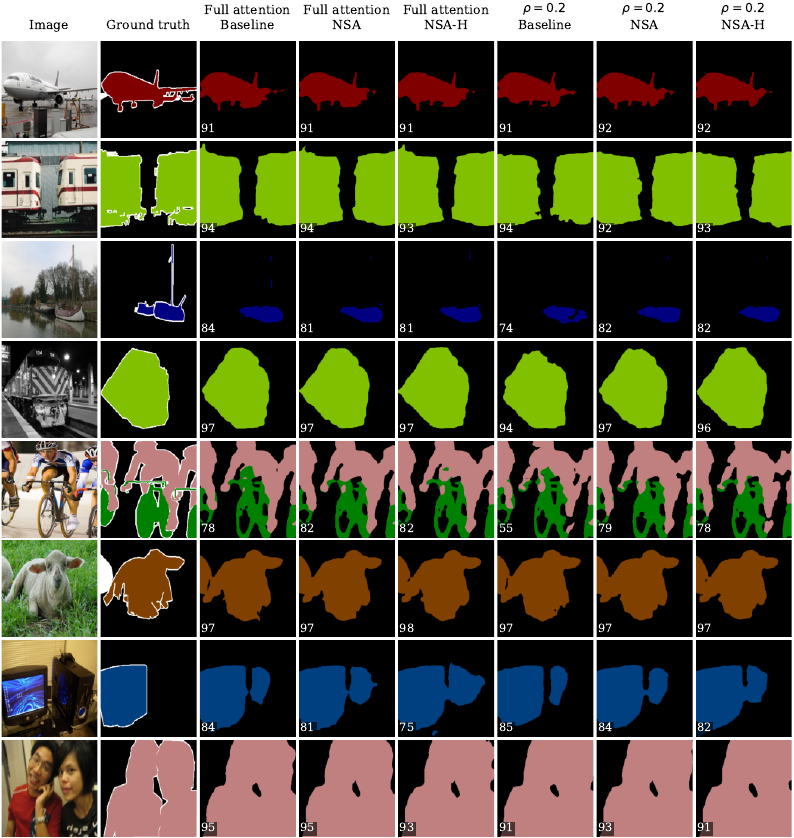}
\caption{Semantic segmentation with a UPerNet head on DeiT-S, first eight Pascal VOC validation images (no selection), with full attention and with $40\%$ of the relations removed at random ($\rho=0.2$, same noise draw for all models). Bottom left: mIoU (\%) of the image. The three models were retrained with the settings and seed of Table~\ref{tab:v5seg} for this figure; their mIoU on the full validation set is within the variation across seeds of the table.}
\label{fig:v5seg}
\end{figure*}

\begin{table}[!t]
\caption{Semantic Segmentation With a UPerNet Head: mIoU (\%), Mean $\pm$ Standard Deviation Over Two Seeds, With Full Attention, Relations Removed at Random ($\rho=0.6$, $\rho=0.2$), and Top-$8$ Attention. Best per Dataset and Backbone in Bold.}
\label{tab:v5seg}
\centering
\footnotesize
\setlength{\tabcolsep}{1.6pt}
\begin{tabular}{@{}lll cccc@{}}
\toprule
Dataset & Backbone & Method & Clean & $\rho{=}0.6$ & $\rho{=}0.2$ & Top-8\\
\midrule
Pet & DeiT-S & Baseline & 82.45{\tiny$\pm$0.04} & 81.72{\tiny$\pm$0.01} & 80.16{\tiny$\pm$0.17} & 79.21{\tiny$\pm$0.29}\\
 &  & NSA & \textbf{82.63}{\tiny$\pm$0.03} & \textbf{82.37}{\tiny$\pm$0.01} & \textbf{81.94}{\tiny$\pm$0.03} & \textbf{80.02}{\tiny$\pm$0.08}\\
 &  & NSA-H & 82.61{\tiny$\pm$0.01} & 82.32{\tiny$\pm$0.00} & 81.85{\tiny$\pm$0.06} & 79.90{\tiny$\pm$0.08}\\
\midrule
 & Swin-T & Baseline & 83.18{\tiny$\pm$0.01} & 83.02{\tiny$\pm$0.02} & 82.65{\tiny$\pm$0.04} & 82.88{\tiny$\pm$0.04}\\
 &  & NSA & \textbf{83.39}{\tiny$\pm$0.09} & \textbf{83.24}{\tiny$\pm$0.11} & \textbf{82.93}{\tiny$\pm$0.11} & 83.16{\tiny$\pm$0.09}\\
 &  & NSA-H & 83.35{\tiny$\pm$0.09} & 83.20{\tiny$\pm$0.09} & 82.89{\tiny$\pm$0.10} & \textbf{83.21}{\tiny$\pm$0.11}\\
\midrule
VOC & DeiT-S & Baseline & 73.89{\tiny$\pm$0.65} & 71.27{\tiny$\pm$0.52} & 65.90{\tiny$\pm$0.62} & 62.05{\tiny$\pm$1.45}\\
 &  & NSA & 74.27{\tiny$\pm$0.26} & 72.99{\tiny$\pm$0.20} & 69.82{\tiny$\pm$0.32} & 65.24{\tiny$\pm$0.34}\\
 &  & NSA-H & \textbf{74.58}{\tiny$\pm$0.38} & \textbf{73.21}{\tiny$\pm$0.43} & \textbf{70.05}{\tiny$\pm$0.13} & \textbf{65.59}{\tiny$\pm$0.53}\\
\midrule
 & Swin-T & Baseline & \textbf{76.03}{\tiny$\pm$0.16} & \textbf{75.00}{\tiny$\pm$0.18} & 73.15{\tiny$\pm$0.08} & \textbf{74.93}{\tiny$\pm$0.49}\\
 &  & NSA & 75.77{\tiny$\pm$0.04} & 74.77{\tiny$\pm$0.12} & \textbf{73.34}{\tiny$\pm$0.08} & 74.43{\tiny$\pm$0.46}\\
 &  & NSA-H & 75.66{\tiny$\pm$0.17} & 74.55{\tiny$\pm$0.31} & 73.02{\tiny$\pm$0.09} & 74.49{\tiny$\pm$0.06}\\
\bottomrule
\end{tabular}
\end{table}
\emph{Segmentation.} With a UPerNet head (Table~\ref{tab:v5seg}), our objectives do not lower the mIoU with full attention on DeiT-S and make segmentation more robust on Pascal VOC: with $40\%$ of the relations removed, NSA-H is $4.15$ points more accurate than the baseline, and with top-$8$ attention $3.54$ points. Fig.~\ref{fig:v5seg} illustrates the removal of relations: on the image of cyclists, the baseline loses most of the bicycles, whereas NSA and NSA-H keep them; on most other images, the three models remain close. On Oxford-IIIT Pet, a three-class task on which the baseline is already robust, the gains are smaller ($1.78$ points at $\rho=0.2$). On Swin-T, all differences are at most $0.5$ point on both datasets, and the full-attention mIoU on Pascal VOC is $0.27$ to $0.37$ points lower than that of the baseline. These results are based on two seeds.

\subsection{Cost}
\emph{Cost.} On pretrained backbones, a training step with NSA costs $1.6$ to $1.7$ times that of the baseline, and with NSA-H $1.7$ to $2.2$ times. Unlike Section~\ref{sec:exp-acc}, we did not train a compute-matched baseline in this setting.

\section*{Acknowledgment}
This work was granted access to the HPC resources of IDRIS under the allocation AD010614746R2 made by GENCI. Claude (Anthropic) was used to translate some paragraphs of the manuscript from French into English. The authors reviewed all the content and take full responsibility for it.

\end{document}